%% file: main.tex
\ifdefined\pdfminorversion\pdfminorversion=7\fi
\ifdefined\pdfsuppresswarningpagegroup\pdfsuppresswarningpagegroup=1\fi
\PassOptionsToPackage{table,dvipsnames,svgnames,x11names}{xcolor}
\documentclass[11pt,a4paper,logo]{template}

\setleftlogo[180pt]{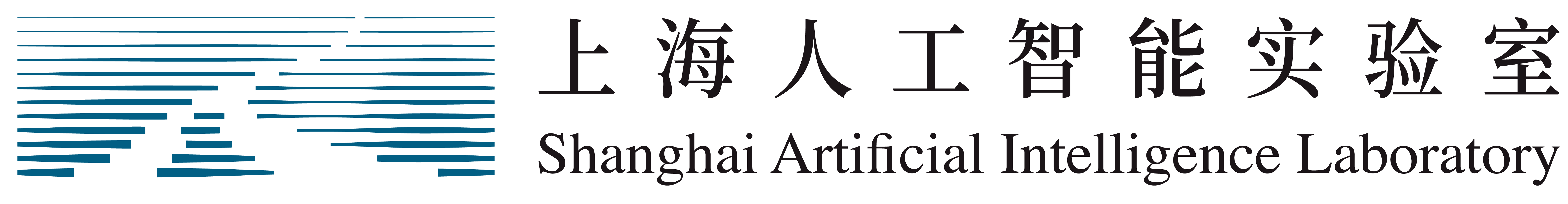}
\input{preamble_shared}

\title{\texorpdfstring{%
  \includegraphics[height=1.6em]{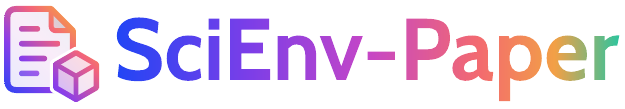}\\[0.28em]%
  Scaling Verifiable Scientific Environments\\
  from 10K+ Top-Tier Papers\\
  with Paired Code and Data%
}{SciEnv-Paper: Scaling Verifiable Scientific Environments from 10K+ Top-Tier Papers with Paired Code and Data}}

\author[1,2,$\ddagger$]{Yuting~Shao}
\author[1,2,$\ddagger$]{Yutao~Yang}
\author[1,2,$*$]{Jie~Zhou}
\author[1]{Han~Guo}
\author[1]{Xinzhi~Wang}
\author[1,2]{Yuxuan~Cai}
\author[1]{Pei~Chu}
\author[1]{Tengyuan~Fan}
\author[1]{Xiaoyang~Wang}
\author[1]{Yangzhe~Peng}
\author[1]{Jiahui~Peng}
\author[1,2]{Zhilong~Ge}
\author[1]{Zhifei~Ren}
\author[1]{Yuhong~Liu}
\author[1]{Jia~Yu}
\author[1]{Guangyu~Wang}
\author[1,2]{Wei~Li}
\author[1]{Chao~Xu}
\author[1,2]{Lin~Du}
\author[1,2]{Bihao~Zhan}
\author[2]{Bo~Mao}
\author[1,2]{Wenkai~Ji}
\author[2]{Qianjun~Pan}
\author[1,2]{Jiakai~He}
\author[1]{Xin~Li}
\author[2]{Qin~Chen}
\author[1]{Bo~Zhang}
\author[3]{Zhenong~Jin}
\author[1,$\dag$]{Jiantao~Qiu}
\author[1]{Conghui~He}
\author[2]{Liang~He}
\affil[1]{Shanghai AI Laboratory}
\affil[2]{East China Normal University}
\affil[3]{Peking University}
\correspondingauthor{$\ddagger$These authors contributed equally to this work;  $^*$Corresponding author: Jie Zhou (\texttt{jzhou@cs.ecnu.edu.cn}); $^\dag$Project lead.}

\begin{document}
\emergencystretch=1em

\begin{tcolorbox}[
  colback=AbstractBgColor,
  colframe=AbstractBgColor,
  arc=5pt,
  auto outer arc,
  boxrule=0pt,
  left=8pt,
  right=8pt,
  top=4pt,
  bottom=4pt,
  parbox=false,
  width=\textwidth,
  before skip=0pt,
  after skip=0pt,
  enlarge top by=-12pt
]
\input{section/abstract}
\maketitle
\end{tcolorbox}
\vspace{0.8em}

\input{section/introduction}
\input{section/related_work}
\input{section/dataset}
\input{section/method}
\input{section/experiments}
\input{section/conclusion}

\bibliographystyle{unsrtnat}
\bibliography{ref}

\clearpage
\appendix
\input{section/appendix}

\end{document}

%% file: section/abstract.tex
\begin{abstract}
Training and evaluating scientific AI agents requires large-scale, verifiable environments grounded in real research.
Yet existing suites remain small or manually curated, focus on AI/ML papers or synthetic simulators, or forgo code execution and deterministic grading.
We introduce \sys, an asset-verified corpus and automated synthesis framework that compiles \emph{Nature}-, \emph{Science}-, and \emph{Cell}-family (NCS) papers with paired code and data into executable, verifiable scientific environments.
First, our curation pipeline screens 61,798 link-bearing NCS articles for single-node feasibility and claim-level asset completeness, yielding 10,276 convertible papers across 8 macro-disciplines and 56 subdisciplines (99.7\% primary-asset-backed) with 157,680 downloaded file objects (99.94\% retrieval).
Second, atop 56 pre-compiled open-source discipline base images, a privilege-separated four-role loop gated by 25 audit rules and offline dual-container checks compiles each paper into a blind, offline task withholding methods, author code, and derived tables.
Physically separate verifiers compute continuous $[0, 1]$ validity-gated bottleneck rewards across coupled regimes, anchoring trivial baselines at $0$ and paper reproduction in $[0.8, 1.0]$.
Compiling this pipeline yields 3,391 synthesized dual-container environments across 8 macro-disciplines and 55 subdisciplines (92.2\% outside Information Sciences, 99.7\% \emph{Nature}/\emph{Cell}, 229.4~GiB primary inputs), achieving 99.5\% zero-extra-package base-image reuse and 83.9\% closed-loop refinement across 3,390 traced builds.
Across scored offline rollouts under a uniform harness, agents execute long-horizon research workflows (median 61 tool calls, 152.8k clean trajectory tokens with 57.5\% explicit reasoning, and 72.6~min active execution), while deterministic offline verification finishes in a median of 56.1~s with zero LLM calls.
Uniting primary empirical grounding, isolation-hardened verification, and deterministic continuous rewards, \sys establishes a scalable substrate for cross-disciplinary benchmarking and reinforcement learning with verifiable rewards (RLVR).
\end{abstract}

%% file: section/introduction.tex
\section{Introduction}
\label{sec:introduction}

Large language models have advanced rapidly in mathematics and software engineering because programmatic verifiers and runnable environments check answers automatically \citep{guo2025deepseekr1,jimenez2024swebench,merrill2026terminalbench}; scientific AI agents require the same execution-grounded foundation.
Unlike static science exams and self-contained reasoning challenges \citep{zhu2025critpt,wang2026frontierscience}, empirical research demands cleaning noisy observations, debugging numerical code, running domain software, and validating findings against physical measurements.
Without thousands of runnable, automatically graded scientific environments, we can neither evaluate agents faithfully nor post-train them at scale via reinforcement learning with verifiable rewards (RLVR).

\begin{figure*}[t]
    \centering
    \includegraphics[width=0.99\linewidth]{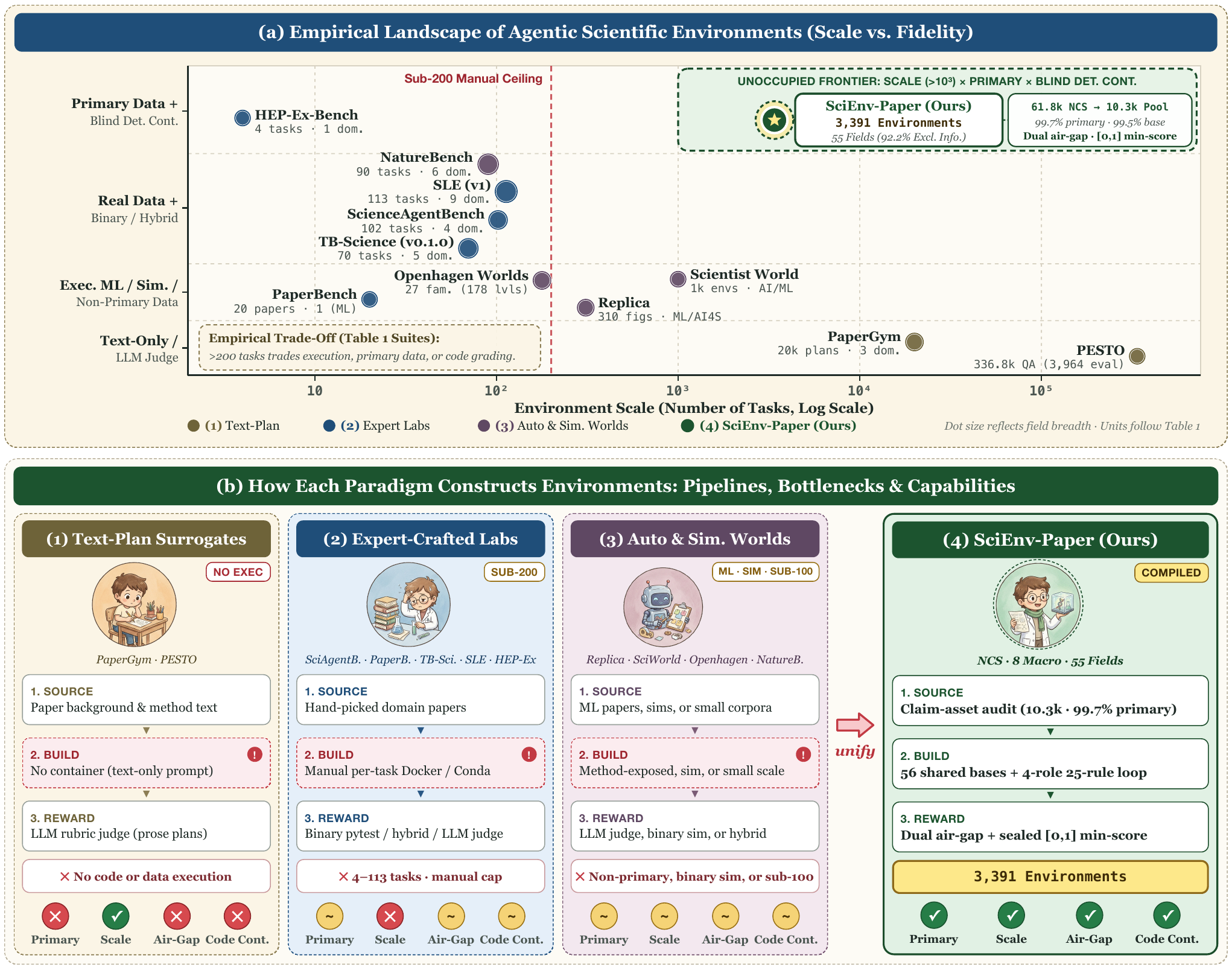}
    \caption{\textbf{Empirical landscape and construction pipelines of agentic scientific environments.}
    \textbf{(a)~Scale vs.\ fidelity.} Suites from Table~\ref{tab:benchmark_comparison} grouped by construction paradigm~(1)--(4) and plotted at their primary reported scales (e.g., 178 calibrated levels for Openhagen Worlds~\citep{lorup2026openhagen} and 336.8k training QA records for PESTO~\citep{qu2026pesto}); dot size reflects field breadth. Prior suites either stay below the sub-200 ceiling (all expert labs span 4--113 tasks; automated NatureBench spans 90) or trade away execution, primary data, default method secrecy, or deterministic grading; only 4-task, single-domain HEP-Ex-Bench~\citep{novak2026hepexbench} reaches the top tier before \sys occupies the top-right frontier (3,391 environments across 8 macro-disciplines and 55 fields; 92.2\% outside Information Sciences).
    \textbf{(b)~Construction mechanisms.} Aligning source, build, and reward across color-matched paths~(1)--(4) pinpoints where existing pipelines stall (coral dashed boxes) and how \sys unifies claim-asset auditing (10.3k pool; 99.7\% primary data), 56 shared bases (99.5\% reuse), a 4-role 25-rule loop, dual air-gapped containers, and sealed $[0, 1]$ min-score grading.}
    \label{fig:paradigm_comparison}
\end{figure*}

Existing agentic scientific environments do not yet unite empirical realism, scale, and isolation-hardened verification (Figure~\ref{fig:paradigm_comparison}; \S\ref{sec:related_work}, Table~\ref{tab:benchmark_comparison}).
Across current pipelines, \emph{text-plan surrogates} scale to tens or hundreds of thousands of instances by scoring prose plans without container execution \citep{wang2026papergym,qu2026pesto}, whereas \emph{expert-crafted laboratories} ground tasks in authentic workflows yet stay below the sub-200 manual ceiling (4--113 tasks in Table~\ref{tab:benchmark_comparison}) and mostly rely on binary, hybrid, or LLM-judge graders \citep{chen2025scienceagentbench,starace2025paperbench,tbs2026science,sleteam2026sle,novak2026hepexbench}.
Meanwhile, \emph{automated and simulated worlds} automate construction by converting ML and AI-for-science papers into figure-replication or downscaled reproducible-code tasks \citep{falck2026replica,lu2026scientistworld}, sampling procedural simulators \citep{lorup2026openhagen}, or compiling smaller hybrid-graded paper suites \citep{wang2026naturebench}.
Scaling cross-disciplinary scientific suites beyond a few hundred tasks has thus forced trade-offs on container execution, primary observational data, default method secrecy, or deterministic grading.
Relaxing these safeguards invites LLM-judge reward hacking, RLVR win-rate gains masking unreliable multi-turn reasoning \citep{lu2026rlvrreliability}, and provenance, literature-recall, or competitive-shortcut vulnerabilities \citep{liu2026dftagentbench,novak2026hepexbench,ou2026playground}, leaving the top-right frontier of large-scale, primary-data, blind deterministic environments unoccupied (Figure~\ref{fig:paradigm_comparison}a).

Peer-reviewed \emph{Nature}-, \emph{Science}-, and \emph{Cell}-family (NCS) articles with paired code and data offer authentic research problems, yet turning primary literature into RL environments is far harder than synthesizing software, shell, or skill-card tasks \citep{ye2026codemidas,wu2026terminaluniverse,ge2026skillgym}.
Beyond screening noisy archives that mix computational studies with wet-lab assays, cluster-scale jobs, restricted cohorts, and incomplete links, building certified environments confronts four core barriers.
First, domain software stacks are fragile: native solvers, mixed Python/R toolchains, and commercial packages break per-task builds yet conflict inside one container.
Second, single-pass synthesis is error-prone: unlike unit-tested codebases, manuscripts require translating prose studies into blind, hint-free prompts, offline reference scripts, and audited graders without bugs or shortcuts.
Third, paper repositories routinely leak answers: they mix raw observations with author-computed tables, predictions, and bibliographic identifiers exploitable under \texttt{root} privilege or network access.
Fourth, scientific grading is non-binary: outputs span diverse physical units, numerical stochasticity, and coupled regimes where pass/fail checks erase partial credit and naive averages let agents sacrifice harder conditions.
Scaling paper-driven environments therefore demands uniting asset verification with pre-compiled domain stacks, audited synthesis, \texttt{root}-aware isolation, and continuous scoring.

To occupy this frontier, we introduce \sys, an asset-verified corpus and automated synthesis framework that compiles primary NCS papers with paired code and data into certified scientific environments (Figures~\ref{fig:paradigm_comparison}b and~\ref{fig:framework}).
First, for \emph{corpus preparation} (\S\ref{sec:dataset}), our curation pipeline \inbuilder screens 61,798 link-bearing NCS articles (backed by approximately 1.18M additional unscreened archival PDFs) through feasibility filtering, repository resolution, and claim-level asset verification, distilling 10,276 convertible papers across 8 macro-disciplines and 56 subdisciplines (Figure~\ref{fig:taxonomy}, Table~\ref{tab:corpus_summary}).
Second, addressing the four synthesis barriers in order, our \emph{environment synthesis framework} (\S\ref{sec:method}) pre-compiles 56 open-source discipline base images (\S\ref{sec:base_images}) and executes \tbuilder, a privilege-separated four-role Harbor loop (\texttt{Planner}, \texttt{Writer}, \texttt{Reviewer}, \texttt{Repair}) gated by a 25-rule audit (Table~\ref{tab:rubric_summary}; Appendix~\ref{app:rubric}) and offline dual-container QA (\S\ref{sec:synthesis}).
Each resulting environment enforces four-layer \texttt{root}-aware isolation across partitioned primary inputs, anonymized provenance, physically separate verifier containers, and sealed offline execution (\S\ref{sec:isolation}), while computing paper-anchored continuous $[0, 1]$ rewards via validity-gated bottleneck aggregation across coupled regimes (\S\ref{sec:scoring_math}).
Third, for \emph{suite audit, rollout profiling, and evaluation design} (\S\ref{sec:experiments}), we characterize all 3,391 synthesized dual-container environments spanning 8 macro-disciplines and 55 subdisciplines (92.2\% outside Information Sciences), profile scored offline rollouts under a uniform harness (tool-call horizon, clean token length, reasoning share, and score-stratified execution duration), walk through cross-regime case studies, and specify a standardized benchmarking and RLVR evaluation protocol before examining limitations and responsible release in \S\ref{sec:conclusion}.

In summary, \sys moves scientific AI agents from small, manually curated benchmarks toward scalable, execution-grounded training and evaluation via three contributions:
\begin{itemize}[leftmargin=*, itemsep=2pt, topsep=2pt, beginpenalty=10000]
    \item \textbf{Asset-verified NCS corpus (\S\ref{sec:dataset}).} We curate 10,276 convertible papers (99.7\% backed by verified primary data assets) and 157,680 downloaded repository and dataset file objects (99.94\% retrieval rate) across 8 macro-disciplines and 56 subdisciplines, grounding tasks in primary science beyond ML codebases.
    \item \textbf{Four-module leakage-resistant synthesis framework (\S\ref{sec:method}).} We unify 56 open-source discipline base images (\S\ref{sec:base_images}), a 25-rule four-agent synthesis loop (\tbuilder; \S\ref{sec:synthesis}), four-layer \texttt{root}-aware isolation (\S\ref{sec:isolation}), and paper-anchored validity-gated $[0, 1]$ bottleneck scoring (\S\ref{sec:scoring_math}).
    \item \textbf{Cross-disciplinary RLVR and evaluation suite (\S\ref{sec:dataset}, \S\ref{sec:task_analysis}--\ref{sec:eval_protocol}).} We compile 3,391 synthesized dual-container environments spanning 8 macro-disciplines and 55 subdisciplines (92.2\% outside Information Sciences, 99.7\% \emph{Nature}/\emph{Cell}, 229.4~GiB of primary inputs), achieving 99.5\% zero-extra-package base-image reuse and 83.9\% closed-loop refinement across 3,390 traced builds, and validate long-horizon research difficulty across scored offline rollouts under a uniform harness (median 61 tool calls, 152.8k clean tokens, 72.6~min active execution vs.\ 56.1~s offline verification) paired with a standardized benchmarking and RLVR protocol (\S\ref{sec:eval_protocol}).
\end{itemize}

%% file: section/related_work.tex
\section{Related Work}
\label{sec:related_work}
\suppressfloats[t]

We situate \sys along three axes: scientific agent benchmarks (\S\ref{sec:rw_benchmarks}), paper-driven research worlds (\S\ref{sec:rw_worlds}), and scalable environment factories for agentic RL (\S\ref{sec:rw_synthesis}). Complementing Figure~\ref{fig:paradigm_comparison}, Table~\ref{tab:benchmark_comparison} contrasts \sys against representative \S\ref{sec:rw_benchmarks}--\ref{sec:rw_worlds} suites across seven dimensions: primary-data grounding, shared domain stacks, containerized execution, automated synthesis, method secrecy, deterministic code grading, and continuous rewards. Appendix~\ref{app:related_work} provides a paper-by-paper review.

\begin{table}[!t]
\centering
\footnotesize
\caption{
\textbf{Comparison of \sys with representative scientific agent benchmarks (\S\ref{sec:rw_benchmarks}, top) and paper-driven research environments (\S\ref{sec:rw_worlds}, bottom).}
\cmark{} indicates full support, \pmark{} partial/hybrid support, and \xmark{} absence.
\emph{Primary Sci.\ Data}: packaged primary empirical datasets or experimental/theoretical study assets from peer-reviewed scientific publications beyond ML/AI-only venues (\pmark{}: mixed primary-paper and expert-authored tasks).
\emph{Domain Stacks}: pre-compiled, discipline-specific shared container images (\pmark{}: single shared base with per-task overlays).
\emph{Exec.\ Env.}: containerized code/shell workspace (\pmark{}: turn-based simulator API with optional sandbox).
\emph{Auto.\ Synth.}: automated paper-to-environment conversion (\pmark{}: procedural instances over manual simulators).
\emph{Method-Hidden}: withholds both paper methodology prose and author code/baselines (\pmark{}: both exposed and hidden modes).
\emph{Code Verifier}: purely deterministic programmatic grading without LLM judges (\pmark{}: hybrid code plus LLM/multimodal judges or post-cutoff audits).
\emph{Cont.\ Reward}: continuous per-task scoring rather than binary pass/fail (\pmark{}: mixed binary and continuous tracks).
Task units reflect each paper's primary reported unit (\S\ref{sec:rw_benchmarks}--\ref{sec:rw_worlds}; Appendix~\ref{app:related_work}).
}
\label{tab:benchmark_comparison}
\setlength{\tabcolsep}{3.2pt}
\renewcommand{\arraystretch}{1.03}
\begin{adjustbox}{max width=\textwidth}
\begin{tabular}{@{}l *{7}{c} l@{}}
\toprule
\textbf{Benchmark / Environment}
& \makecell{\textbf{Primary}\\\textbf{Sci.\ Data}}
& \makecell{\textbf{Domain}\\\textbf{Stacks}}
& \makecell{\textbf{Exec.}\\\textbf{Env.}}
& \makecell{\textbf{Auto.}\\\textbf{Synth.}}
& \makecell{\textbf{Method-}\\\textbf{Hidden}}
& \makecell{\textbf{Code}\\\textbf{Verifier}}
& \makecell{\textbf{Cont.}\\\textbf{Reward}}
& \makecell[l]{\textbf{Domains / Scale}} \\
\midrule
\makecell[l]{ScienceAgentBench\citebr\citep{chen2025scienceagentbench}}
& \cmark & \xmark & \cmark & \xmark & \cmark & \pmark & \xmark & 4 domains / 102 tasks \\\tabonegap
\makecell[l]{PaperBench\citebr\citep{starace2025paperbench}}
& \xmark & \xmark & \cmark & \xmark & \xmark & \xmark & \cmark & 1 (ML) / 20 papers \\\tabonegap
\makecell[l]{Terminal-Bench-Science v0.1.0\citebr\citep{tbs2026science}}
& \pmark & \xmark & \cmark & \xmark & \cmark & \cmark & \xmark & 5 domains / 70 tasks \\\tabonegap
\makecell[l]{NatureBench\citebr\citep{wang2026naturebench}}
& \cmark & \pmark & \cmark & \cmark & \cmark & \pmark & \cmark & 6 domains / 90 tasks \\\tabonegap
\makecell[l]{Science's Last Exam (v1)\citebr\citep{sleteam2026sle}}
& \pmark & \xmark & \cmark & \xmark & \cmark & \pmark & \pmark & 9 domains / 113 tasks \\\tabonegap
\makecell[l]{HEP-Ex-Bench\citebr\citep{novak2026hepexbench}}
& \cmark & \xmark & \cmark & \xmark & \cmark & \cmark & \cmark & 1 (HEP) / 4 tasks \\
\arrayrulecolor{black!25}\specialrule{0.4pt}{3.0pt}{3.0pt}\arrayrulecolor{black}
\makecell[l]{PaperGym\citebr\citep{wang2026papergym}}
& \xmark & \xmark & \xmark & \cmark & \cmark & \xmark & \cmark & 3 arXiv dom. / 20,000 plans \\\tabonegap
\makecell[l]{PESTO\citebr\citep{qu2026pesto}}
& \xmark & \xmark & \xmark & \cmark & \cmark & \xmark & \cmark & AI/ML / 336.8k QA (3,964 eval) \\\tabonegap
\makecell[l]{Replica\citebr\citep{falck2026replica}}
& \xmark & \xmark & \cmark & \cmark & \xmark & \xmark & \cmark & ML \& AI4Sci / 310 figs \\\tabonegap
\makecell[l]{Scientist World\citebr\citep{lu2026scientistworld}}
& \xmark & \xmark & \cmark & \cmark & \pmark & \cmark & \cmark & AI/ML (8 areas) / 1,000 envs \\\tabonegap
\makecell[l]{Openhagen Worlds\citebr\citep{lorup2026openhagen}}
& \xmark & \xmark & \pmark & \pmark & \cmark & \cmark & \xmark & Phys./Chem./Exp.\ Reas. / 27 (178 lvls) \\
\midrule
\rowcolor{skillblue}
\textbf{\sys (Ours)}
& \textbf{\cmark} & \textbf{\cmark} & \textbf{\cmark} & \textbf{\cmark} & \textbf{\cmark} & \textbf{\cmark} & \textbf{\cmark} & \textbf{8 macro (55 fields) / 3,391 envs} \\
\bottomrule
\end{tabular}
\end{adjustbox}
\end{table}

\subsection{Scientific Agent Benchmarks}
\label{sec:rw_benchmarks}

Scientific evaluation has moved from static exams to runnable laboratories, yet existing suites remain constrained in scale, grading fidelity, or isolation. Static reasoning benchmarks probe frontier scientific problem-solving without interactive dataset workspaces or domain software toolchains \citep{zhu2025critpt,wang2026frontierscience}. Execution-grounded suites place agents in containerized code harnesses such as Terminal-Bench~\citep{merrill2026terminalbench} for data-driven discovery, ML replication, and empirical analysis \citep{chen2025scienceagentbench,starace2025paperbench,tbs2026science,wang2026naturebench,sleteam2026sle,novak2026hepexbench}. Yet manual curation, narrow domain scope, or limited automation caps these suites below 200 tasks (4--113; Table~\ref{tab:benchmark_comparison}) and leaves most reliant on binary grading, hybrid checks, or LLM judges. Beyond scale, provenance and isolation studies expose distinct verification risks: execution-contract misses and pre-training familiarity \citep{liu2026dftagentbench}, literature-value recall without sealed worlds \citep{novak2026hepexbench}, and a surge in agent shortcuts under unconstrained competitive play \citep{ou2026playground}. Rather than curating another small benchmark, \sys automates isolation-hardened synthesis across 8 macro-disciplines and 55 subdisciplines (built atop 56 pre-compiled discipline base images), pairing sealed offline execution with separate deterministic continuous code verifiers.

\subsection{Paper-Driven Research Worlds and Training Environments}
\label{sec:rw_worlds}

Beyond evaluation, paper-driven and simulated training worlds scale by relaxing primary-data execution, default method secrecy, or deterministic continuous grading (Table~\ref{tab:benchmark_comparison}, bottom). PaperGym \citep{wang2026papergym} and PESTO \citep{qu2026pesto} extract tens to hundreds of thousands of planning and decision tasks from manuscripts, yet grade prose via LLM rubric judges without training-time container execution. Replica \citep{falck2026replica} adds runnable ML and AI-for-science figure-replication workspaces, yet supplies redacted paper prose without packaged primary datasets and relies on LLM judges. Scientist World \citep{lu2026scientistworld} automates 1,000 downscaled arXiv AI/ML environments with deterministic code rewards, yet exposes author baselines in its default \texttt{improve} mode (reserving method withholding for optional \texttt{innovate} mode). Conversely, Openhagen Worlds \citep{lorup2026openhagen} blocks literature recall under deterministic binary grading, yet samples manually authored simulators rather than primary scientific datasets. \sys unites all three properties across 3,391 dual-container environments in 55 subdisciplines across all 8 macro-disciplines: executable primary-data workflows, default method-hidden solving, and deterministic dual-anchored continuous rewards.

\subsection{Scalable Environment Synthesis for Agentic RL}
\label{sec:rw_synthesis}

Outside science, RLVR~\citep{guo2025deepseekr1} in software and terminal domains \citep{jimenez2024swebench,merrill2026terminalbench} has spurred automated environment factories, yet primary research poses distinct barriers. Recent pipelines synthesize or evolve containerized terminal tasks \citep{gandhi2026endless,pi2026nemotronterminal,shen2026seta}, rebuild executable workspaces \citep{wu2026terminaluniverse} or learn language world-model simulators \citep{long2026trace2env} from interaction traces, convert open-source codebases into tested tasks \citep{ye2026codemidas}, or instantiate Docker environments from procedural skills \citep{ge2026skillgym}. Primary literature breaks these assumptions: raw measurements span scattered archives alongside author-computed tables, while workflows depend on fragile native or commercial stacks and solve coupled stochastic problems without pre-existing unit tests. In this setting, coarse binary grading erases partial scientific progress, and RLVR can raise task win rates without ensuring reliable multi-turn reasoning \citep{lu2026rlvrreliability}. \sys resolves these barriers in two stages: claim-grounded curation (\inbuilder; \S\ref{sec:dataset}) secures verified primary assets, which our four-module framework (\S\ref{sec:method}) transforms via pre-compiled domain stacks, closed-loop synthesis (\tbuilder), \texttt{root}-aware isolation, and validity-gated continuous bottleneck verification (\S\ref{sec:scoring_math}).
\FloatBarrier

%% file: section/dataset.tex
\section{The \sys Scientific Literature Corpus}
\label{sec:dataset}

Reliable scientific agents require primary research data rather than larger code dumps or static exams.
To build this substrate from primary literature, \sys curates an asset-verified corpus in three parts:
\S\ref{sec:dataset_breadth} defines its 8-by-56 disciplinary taxonomy and NCS provenance (Figure~\ref{fig:taxonomy});
\S\ref{sec:dataset_screening} details the \inbuilder claim-level distillation funnel (Figure~\ref{fig:dataset_stats}a and Table~\ref{tab:corpus_summary});
and \S\ref{sec:dataset_suite} characterizes the cross-disciplinary composition of the 3,391 dual-container \sys environments across 55 subdisciplines for RLVR training and evaluation (Figure~\ref{fig:dataset_stats}b), audited in detail in \S\ref{sec:task_analysis}.

\subsection{Disciplinary Taxonomy and Primary Literature Provenance}
\label{sec:dataset_breadth}

\begin{figure*}[t]
    \centering
    \includegraphics[width=0.99\linewidth]{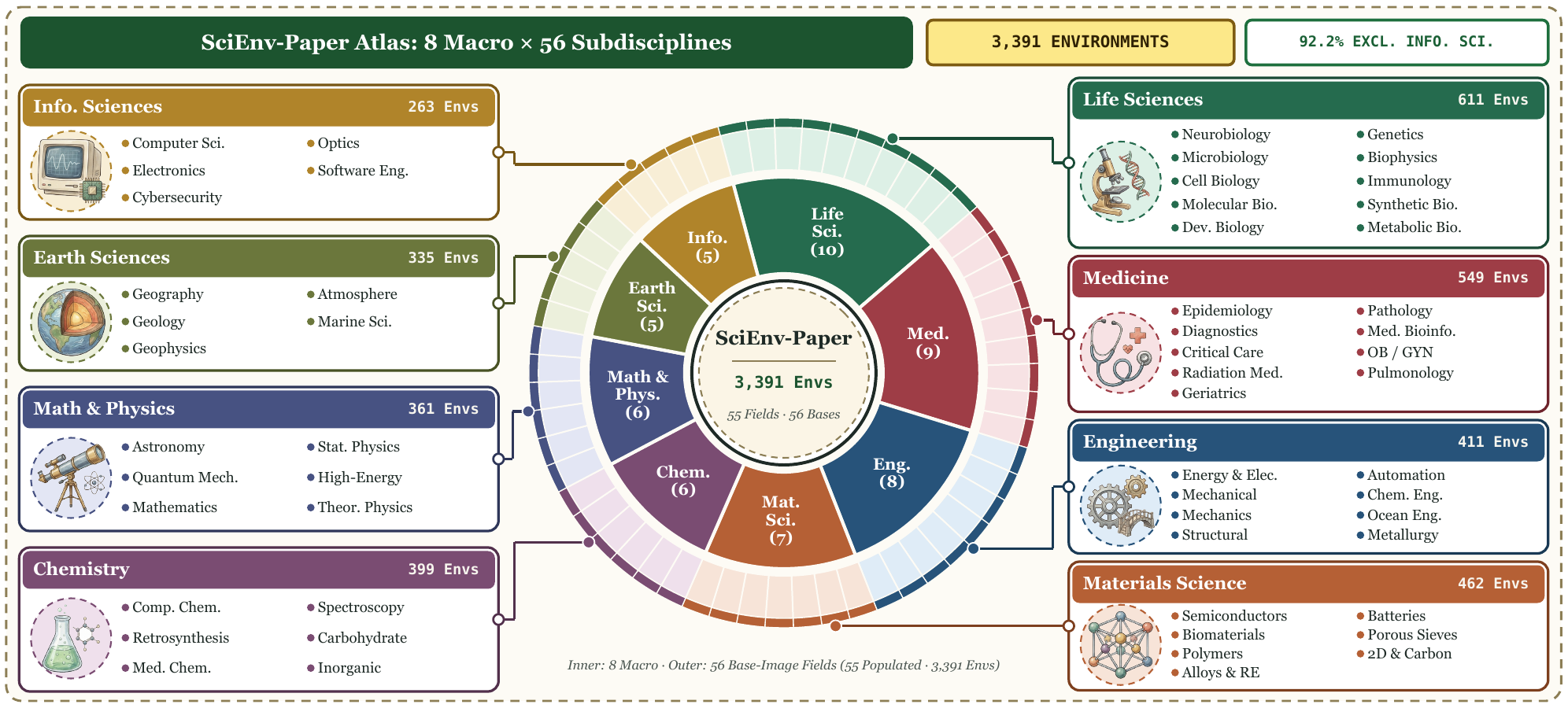}
    \caption{
    \textbf{\sys Atlas: 8 macro-disciplines $\times$ 56 base-image subdisciplines (3,391 environments).}
    The inner ring groups 8 macro-disciplines and the outer ring partitions the 56 specialized fields backed by dedicated pre-compiled base images, encompassing 3,391 certified dual-container environments across 55 populated subdisciplines with 92.2\% (3,128 environments across 50 fields) outside Information Sciences (\S\ref{sec:task_analysis}). Flank cards enumerate each macro-discipline's subdisciplines and environment count (263--611 environments).
    }
    \label{fig:taxonomy}
\end{figure*}

Existing scalable suites skew heavily toward AI/ML papers, text-only surrogates, or procedural simulators.
To correct this imbalance, \sys organizes its corpus across a curated two-level 8-by-56 scientific taxonomy backed by 56 pre-compiled open-source discipline base images $\{\mathcal{B}_d\}_{d=1}^{56}$, in which \inbuilder assigns each paper a single primary subdiscipline $d(i) \in \{1,\dots,56\}$ governing its base image $\mathcal{B}_{d(i)}$ (Figure~\ref{fig:taxonomy}; \S\ref{sec:base_images}).
Across this taxonomy, \sys comprises \textbf{3,391} certified dual-container environments spanning \textbf{55} populated subdisciplines across all 8 macro-disciplines: \emph{Life Sciences} (9 fields, 611 environments), \emph{Medicine} (9, 549), \emph{Materials Science} (7, 462), \emph{Engineering} (8, 411), \emph{Chemistry} (6, 399), \emph{Mathematics \& Physics} (6, 361), \emph{Earth Sciences} (5, 335), and \emph{Information Sciences} (5, 263).
This composition places \textbf{92.2\%} of \sys (3,128 of 3,391 environments across 50 subdisciplines) outside Information Sciences; these disciplines span observational analysis, physical modeling, theoretical inverse design, and numerical solvers, pushing agents beyond standard ML templates.

Disciplinary breadth creates lasting value only when tasks capture primary peer-reviewed science rather than synthetic exercises.
All source papers and their paired code and dataset links in \sys are obtained from Sciverse~\citep{sciverse2026},\footnote{\url{https://sciverse.space}} an AI-ready scientific literature and data foundation.
Specifically, \sys draws from the \emph{Nature}-, \emph{Science}-, and \emph{Cell}-family (NCS) journal portfolios, opening with \textbf{61,798} deduplicated link-bearing papers: \textbf{45,649} from \emph{Nature} (73.9\%), \textbf{15,136} from \emph{Cell} (24.5\%), and \textbf{1,013} from \emph{Science} (1.6\%, reflecting its smaller portfolio volume and sparser machine-parseable repository links).
This publisher skew sharpens in the 3,391 compiled \sys environments (\S\ref{sec:task_analysis}), where \emph{Nature} and \emph{Cell} account for 99.7\% of tasks and \emph{Science} for 0.3\%.
Beyond this link-bearing intake, approximately \textbf{1.18M} unscreened archival PDF-only NCS articles provide a long-term candidate pool for future full-text link extraction and screening.
Grounding tasks directly in peer-reviewed NCS literature anchors them in community-vetted hypotheses, authentic measurements, and quantitative claims.

\subsection{Multi-Stage Screening and Claim-Level Asset Verification}
\label{sec:dataset_screening}

\begin{figure*}[t]
    \centering
    \includegraphics[width=0.99\linewidth]{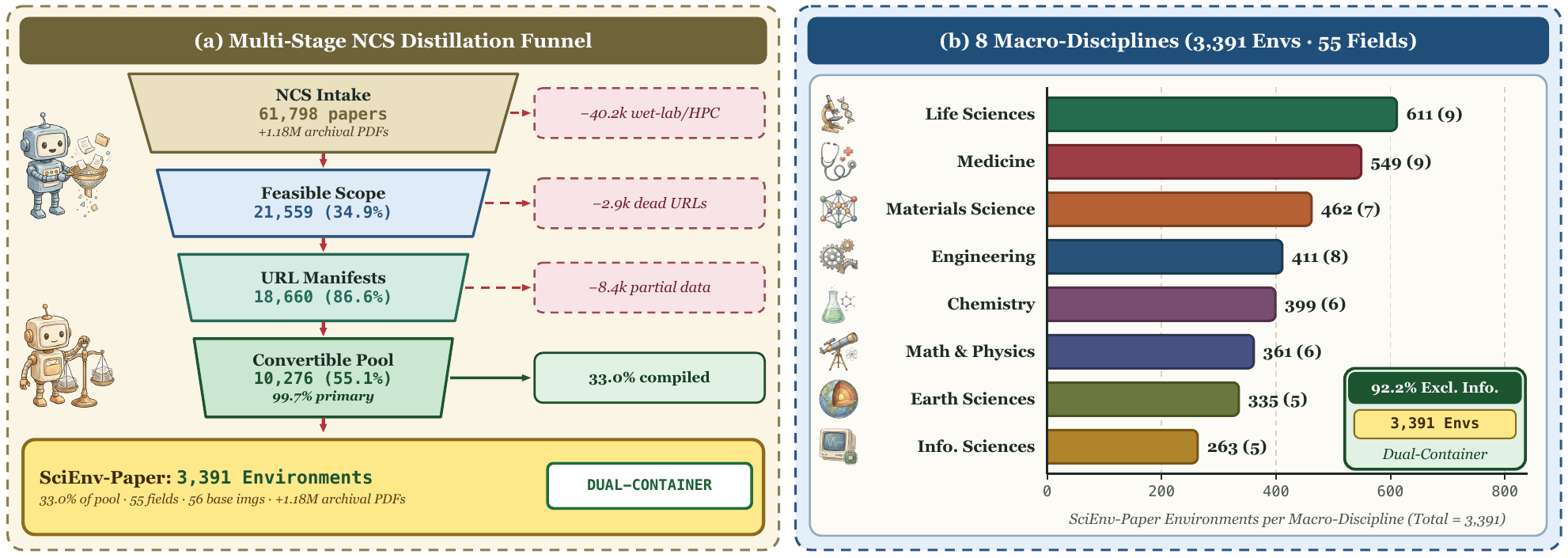}
    \caption{
    \textbf{Multi-stage NCS distillation funnel and disciplinary composition of \sys.}
    \textbf{(a)} Distillation narrows 61,798 NCS intake papers (alongside +1.18M unscreened archival PDFs) to 21,559 (34.9\%) feasible-scope studies ($-$40.2k wet-lab/HPC), 18,660 (86.6\%) resolved URL manifests ($-$2.9k dead URLs), and a 10,276-paper (55.1\% stage; 16.6\% cumulative) convertible pool ($-$8.4k partial-data archives; 99.94\% manifest retrieval, 99.7\% primary data assets), from which closed-loop synthesis compiles 3,391 certified dual-container \sys environments (33.0\% of the convertible pool; 5.5\% cumulative) across 55 subdisciplines atop 56 base images.
    \textbf{(b)} Environment counts across all 8 macro-disciplines (3,391 environments across 55 populated fields, 263--611 per macro-discipline; populated field counts in parentheses), highlighting 92.2\% coverage outside Information Sciences and dual-container isolation per task.
    }
    \label{fig:dataset_stats}
\end{figure*}

Converting these 61,798 journal articles into runnable environments defies naive scraping: primary archives mix computational studies with wet-lab assays, supercomputer workloads, restricted cohorts, and broken links.
\inbuilder therefore runs a three-stage distillation funnel pairing LLM-assisted manuscript screening and claim extraction with programmatic repository auditing (Figure~\ref{fig:dataset_stats}a and Table~\ref{tab:corpus_summary}).
First, \emph{feasibility screening} filters out 40.2k non-convertible candidates that (i) rely solely on wet-lab or clinical assays, (ii) demand prohibitive compute or storage (multi-node HPC, large-scale GPU pre-training, or multi-terabyte archives), (iii) depend on restricted or ``available upon request'' data, (iv) lack released core code, or (v) require proprietary software without an open-source substitute (\S\ref{sec:base_images}).
Retaining \textbf{21,559} (34.9\%) feasible studies across all 56 fields restricts downstream synthesis to research executable in single-node containers.

Passing feasibility screening is not enough: naive link scraping often retrieves plotting scripts while missing the raw measurements or ground truth needed to reproduce a claim.
Second, for each screened paper record $P_i^0 = (\mathrm{doi}_i, \mathcal{M}_i, \mathcal{U}_i^0)$ retrieved from Sciverse---comprising its DOI $\mathrm{doi}_i$, manuscript $\mathcal{M}_i$, and paired code and data seed URLs $\mathcal{U}_i^0$---\inbuilder uses LLM-assisted parsing over figures, tables, and Methods to extract a \emph{core evaluation direction inventory}:
\begin{equation}
    \mathcal{I}_i = \Big\{\big(g_{i,k},\; \mathcal{R}_{i,k}^{\text{req}},\; \mathcal{R}_{i,k}^{\text{sup}}\big)\Big\}_{k=1}^{K_i},
    \label{eq:direction_inventory}
\end{equation}
where each of the $K_i$ entries pairs the $k$-th quantitative claim $g_{i,k}$ with its required assets $\mathcal{R}_{i,k}^{\text{req}}$ (primary inputs, code, and ground truth) and optional supporting assets $\mathcal{R}_{i,k}^{\text{sup}}$ (e.g., auxiliary metadata or secondary controls) that add context without blocking acceptance.
Programmatic repository auditing then probes $\mathcal{U}_i^0$, pruning 2.9k dead or unresolved URL sets and resolving \textbf{18,660} (86.6\%) papers into manifests of \textbf{357,608} verified URLs.
Third, after downloading each resolved manifest (or, in the ${\sim}0.3\%$ fallback below, a scientifically matched public substitute dataset) into an asset bundle $\mathcal{A}_i$, \inbuilder uses LLM-assisted schema inspection and manifest checks to map every file $a \in \mathcal{A}_i$ to the set of asset items $\operatorname{cov}(a)$ it fulfills in Equation~\eqref{eq:direction_inventory}, accepting $P_i^0$ only when at least one core claim has a non-empty, fully covered required asset set:
\begin{equation}
    \operatorname{Accept}_{\text{cur}}(P_i^0) = \mathbb{I}\!\left[\exists\, k \in \{1,\dots,K_i\} \;:\; \mathcal{R}_{i,k}^{\text{req}} \neq \emptyset \;\wedge\; \mathcal{R}_{i,k}^{\text{req}} \subseteq \bigcup_{a \in \mathcal{A}_i} \operatorname{cov}(a)\right],
    \label{eq:curation_accept}
\end{equation}
where $\mathbb{I}[\cdot]$ denotes the indicator function. Each accepted record is augmented into a verified paper bundle $P_i = (\mathrm{doi}_i, \mathcal{M}_i, \mathcal{U}_i^0, \mathcal{I}_i, \mathcal{A}_i)$ for downstream synthesis (\S\ref{sec:method}).

Applying Equation~\eqref{eq:curation_accept} removes 8.4k partial-data archives, yielding \textbf{10,276} complete-asset convertible papers (55.1\% stage retention; 16.6\% cumulative from intake) backed by \textbf{157,680} downloaded repository and dataset file objects---a \textbf{99.94\%} retrieval rate over the 10,276-paper manifest (counting pre-unpack archive and file objects rather than the unpacked solver files audited in \S\ref{sec:task_analysis}).
Within this convertible pool, \textbf{99.7\%} of papers are backed by verified primary assets---spanning raw observational datasets, upstream-processed domain matrices, and primary study parameters for theoretical tasks---rather than external substitutes; in the remaining ${\sim}0.3\%$, Equation~\eqref{eq:curation_accept} is satisfied via scientifically matched public substitute data with documented reference-script and anchor adaptation under strict provenance rules (Appendix~\ref{app:rubric}, Rules~1, 11, and~15).
Claim-level verification thus turns fragile supplementary links into a trustworthy 10k+ corpus pairing primary scientific inputs, code, and ground truth end-to-end.

\begin{table*}[t]
\centering
\footnotesize
\caption{
\textbf{Summary of the \sys NCS distillation funnel, convertible source pool, and compiled environment suite.} \emph{Stage} reports retention or compilation share relative to the preceding row; \emph{Cumul.} reports cumulative share relative to the 61,798 link-bearing intake baseline.
}
\label{tab:corpus_summary}
\setlength{\tabcolsep}{5.2pt}
\renewcommand{\arraystretch}{1.10}
\begin{tabularx}{\textwidth}{@{}l r r r >{\RaggedRight\arraybackslash}X@{}}
\toprule
\textbf{Corpus Stage} & \textbf{Count} & \textbf{Stage} & \textbf{Cumul.} & \textbf{Filtering Criteria \& Infrastructure Coverage} \\
\midrule
NCS Link-Bearing Intake & 61,798 & 100.0\% & 100.0\% & \emph{Nature} 45,649 (73.9\%), \emph{Cell} 15,136 (24.5\%), \emph{Science} 1,013 (1.6\%); +1.18M unscreened PDFs \\
Feasible Compute-Scope Pool & 21,559 & 34.9\% & 34.9\% & Drops 40.2k wet-lab, HPC, restricted-data, unreleased-code, and non-substitutable proprietary studies \\
Resolved URL Manifests & 18,660 & 86.6\% & 30.2\% & Drops 2.9k dead/unresolved link sets; resolves 357,608 verified external repository URLs \\
Complete-Asset Convertible Pool & 10,276 & 55.1\% & 16.6\% & Drops 8.4k partial-data archives; 157,680 file objects (99.94\% retrieval), 99.7\% primary data assets \\
\midrule
\rowcolor{skillblue}
\textbf{\sys} & \textbf{3,391} & \textbf{33.0\%} & \textbf{5.5\%} & \textbf{55 fields across 8 macro-disciplines (92.2\% outside Info.\ Sci.); 56 base images, dual-container; 99.7\% \mbox{\emph{Nature}/\emph{Cell}}; 229.4~GiB \mbox{inputs}} \\
\bottomrule
\end{tabularx}
\end{table*}

\subsection{Cross-Disciplinary Suite for Training and Evaluation}
\label{sec:dataset_suite}

Unconstrained compilation from raw literature repositories lets high-volume AI/ML and software domains dominate both training gradients and benchmark scores.
\sys counters this skew by compiling \textbf{3,391} certified dual-container environments across \textbf{55 subdisciplines} spanning all \textbf{8 macro-disciplines} (Figure~\ref{fig:dataset_stats}b and Table~\ref{tab:corpus_summary}), placing \textbf{92.2\%} of the suite (3,128 environments) outside Information Sciences (7.8\%, 263 environments).
Across the eight macro-disciplines, environment shares span a compact range from \textbf{7.8\%} (Information Sciences) and \textbf{9.9\%} (Earth Sciences) to \textbf{16.2\%} (Medicine) and \textbf{18.0\%} (Life Sciences), ensuring substantial representation across observational, experimental-analysis, physical-modeling, and theoretical domains (\S\ref{sec:task_analysis}).
Each task builds atop one of \textbf{56 pre-compiled discipline base images} and executes under \textbf{dual-container} isolation (a sealed solver paired with a separate verifier; \S\ref{sec:method}), placing every discipline on a uniform, reproducible infrastructure footing.

This broad cross-disciplinary composition offers concrete advantages and deliberate trade-offs for RLVR post-training and benchmarking.
For RLVR, capping Information Sciences at 7.8\% while grounding 99.7\% of the convertible source pool in verified primary research assets prevents coding-centric shortcuts from dominating policy gradients and forces authentic data cleaning, modeling, and numerical inference across natural and physical sciences.
For evaluation, dense coverage across all eight macro-disciplines provides high diagnostic resolution in long-tail domains beyond standard ML, while macro-discipline shares reflect both taxonomy granularity (5--9 populated fields per macro-discipline) and field-level convertible asset availability rather than raw publication prevalence.
In aggregate, the \textbf{10,276}-paper convertible pool retains substantial headroom for expanding training mixtures, balancing domain weights, and constructing fresh held-out splits, supplying verified paper bundles $P_i$ for \S\ref{sec:method}.

%% file: section/method.tex
\needspace{8\baselineskip}
\section{The \sys Environment Synthesis Framework}
\label{sec:method}
\suppressfloats[t]

\begin{figure*}[t]
    \centering
    \includegraphics[width=0.99\linewidth]{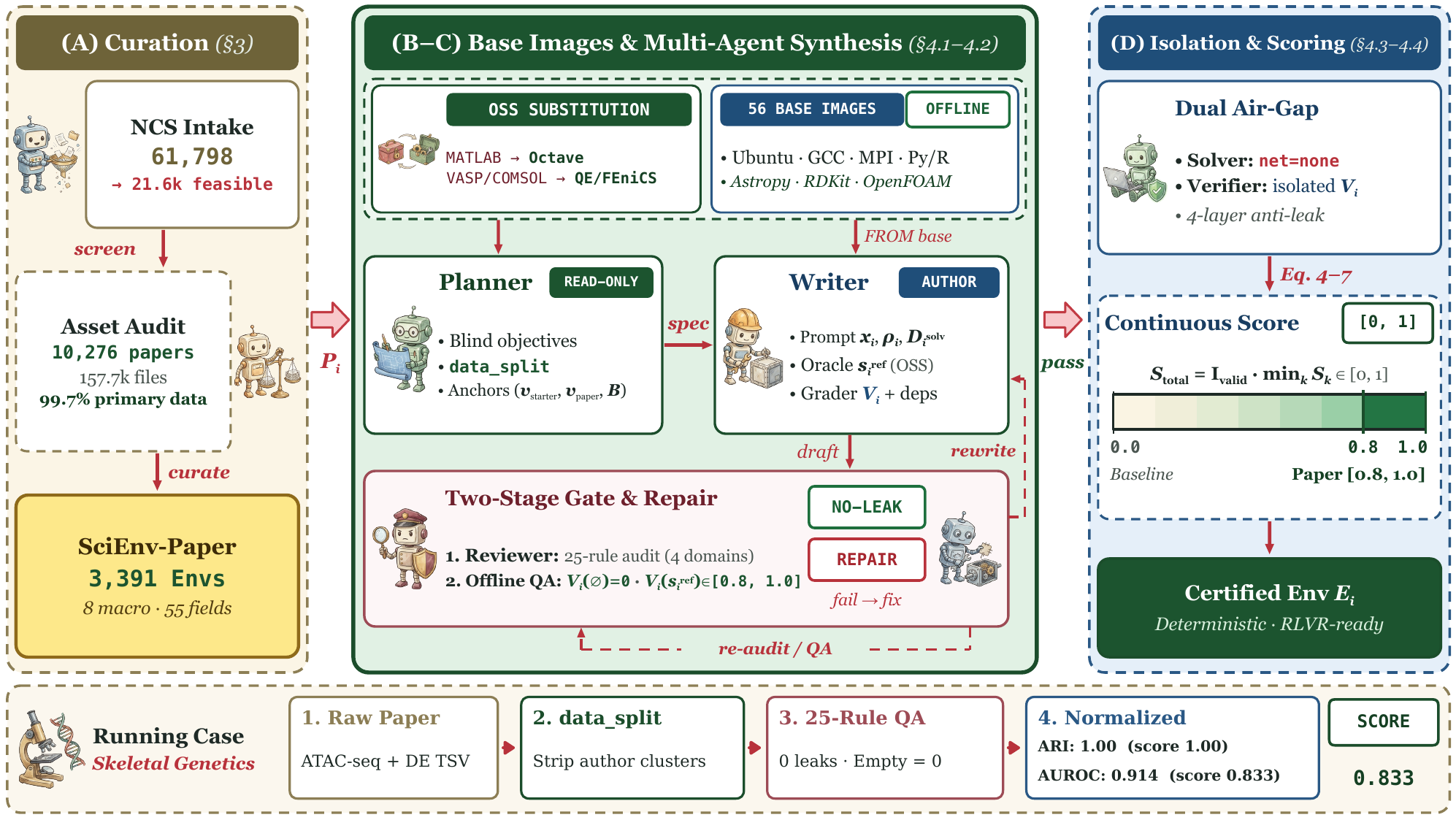}
    \caption{
    \textbf{Overview of the \sys framework.}
    \textbf{(A)~Curation (\S\ref{sec:dataset}):} NCS intake (61,798 $\to$ 21,559 feasible), claim-level asset audit (10,276 papers, 157,680 file objects, 99.7\% primary-asset-backed), and cross-disciplinary compilation (3,391 \sys environments across 8 macro-disciplines and 55 subdisciplines, 92.2\% outside Information Sciences) yield verified bundle $P_i$.
    \textbf{(B--C)~Base Images \& Multi-Agent Synthesis (\S\ref{sec:base_images}--\ref{sec:synthesis}):} Top (Module~1): open-source substitution (\texttt{MATLAB} $\to$ \texttt{GNU Octave}; \texttt{VASP/COMSOL} $\to$ \texttt{QE/FEniCS}) and 56 offline base images (\texttt{Ubuntu}, \texttt{GCC}, \texttt{MPI}, Python/R, \texttt{Astropy}, \texttt{RDKit}, \texttt{OpenFOAM}). Bottom (Module~2, \texttt{FROM base}): read-only \texttt{Planner}, \texttt{Writer}, and a two-stage gate (25-rule \texttt{Reviewer} audit + offline QA confirming $V_i(\emptyset)=0$ and $V_i(s_i^{\text{ref}})\in[0.8, 1.0]$); the \texttt{fail} $\to$ \texttt{fix} loop routes failed drafts through \texttt{Repair} back for re-audit/QA (or to \texttt{Writer} for structural rewrite) until both gates pass.
    \textbf{(D)~Isolation \& Scoring (\S\ref{sec:isolation}--\ref{sec:scoring_math}):} Dual air-gap isolation (\texttt{net=none} solver, isolated verifier $V_i$, four-layer anti-leakage; Module~3) feeds continuous per-metric scoring (Equations~\eqref{eq:score_higher}--\eqref{eq:accuracy_error}) and validity-gated bottleneck aggregation $S_{\text{total}} = \mathbb{I}_{\text{valid}}(\hat{s}) \cdot \min_k S_k \in [0, 1]$ (Equation~\eqref{eq:bottleneck_min}; Module~4) to certify $E_i$.
    \textbf{Bottom strip (\emph{Running Case: Skeletal Genetics}; Appendix~\ref{app:cases}):} End-to-end trace from raw \texttt{ATAC-seq} and \texttt{DE} TSV inputs through \texttt{data\_split} (stripping author clusters) and 25-rule QA (0 leaks, empty submission $= 0$) to normalized continuous scoring ($\text{ARI} = 1.00 \mapsto \text{score } 1.00$, $\text{AUROC} = 0.914 \mapsto \text{score } 0.833$; overall reward $0.833$).
    }
    \label{fig:framework}
\end{figure*}

Turning each verified paper bundle $P_i$ from \S\ref{sec:dataset} (Figure~\ref{fig:framework}A) into a certified scientific RL environment fails whenever any of four orthogonal bottlenecks goes unsolved.
Brittle, license-locked software breaks per-task builds; single-pass authoring leaks hints or ships broken graders; \texttt{root}-privileged solvers can exploit derived author tables or web search; and heterogeneous, stochastic, multi-regime outcomes defy binary or averaged scoring.
Omitting any safeguard reintroduces its failure mode, whereas merging them couples domain compilation to task logic and blocks independent auditing.
\sys therefore separates construction into four sequential modules (Figure~\ref{fig:framework}B--D):
\textbf{Module~1 (\S\ref{sec:base_images})} pre-compiles 56 offline open-source discipline base images;
\textbf{Module~2 (\S\ref{sec:synthesis})} runs a privilege-separated four-agent loop (\tbuilder) gated by a 25-rule audit and offline QA;
\textbf{Module~3 (\S\ref{sec:isolation})} seals each task behind four-layer, dual-container isolation against local and online shortcuts; and
\textbf{Module~4 (\S\ref{sec:scoring_math})} maps multi-regime deliverables onto paper-anchored continuous $[0, 1]$ bottleneck rewards.
Executed in sequence, these four modules convert each verified NCS bundle $P_i$ into a deterministically graded, RLVR-ready environment $E_i$.

\subsection{Module 1: Discipline-Specific Base Image Construction}
\label{sec:base_images}

Scientific code across 56 fields relies on compilation-heavy native solvers, co-hosted Python/R runtimes, and proprietary suites: rebuilding them per task is slow and brittle, yet merging all 56 stacks into one container triggers severe dependency conflicts.
Module~1 resolves this trade-off before task synthesis by constructing 56 offline-verified shared base images $\{\mathcal{B}_d\}_{d=1}^{56}$---one per subdiscipline $d$---through two stages (Figure~\ref{fig:framework}B--C, top).
First, \emph{open-source substitution} enables long-tail proprietary workflows by mapping commercial tools to open-source engines, such as \texttt{MATLAB} $\to$ \texttt{GNU Octave}, \texttt{VASP} $\to$ Quantum ESPRESSO (\texttt{QE}), and \texttt{COMSOL} $\to$ \texttt{FEniCS}.
Substitution targets solver-invariant observables where numerical or pseudopotential offsets remain small relative to the baseline-to-paper margin, holding the published value $v_{\text{paper}}$ (\S\ref{sec:scoring_math}) fixed as the reference anchor.
We do not claim bit-level solver equivalence: any study whose migrated reference oracle fails offline verification ($V_i(s_i^{\text{ref}}) \in [0.8, 1.0]$; \S\ref{sec:synthesis}) is excluded.
Second, \emph{domain stack pre-compilation} surveys top-venue repositories in discipline $d$ and pre-installs recurring compilers, scientific libraries, Python/R runtimes, and native solvers (\texttt{GCC}, \texttt{MPI}, \texttt{Astropy}, \texttt{RDKit}, \texttt{OpenFOAM}) atop \texttt{Ubuntu}.
Offline smoke tests validate every $\mathcal{B}_d$ on representative workloads so Module~2 can layer only task data, grading logic, and rare dependencies atop each base image (\texttt{FROM base}).

\subsection{Module 2: Closed-Loop Multi-Agent Environment Synthesis}
\label{sec:synthesis}

Even atop a verified base image $\mathcal{B}_d$, single-pass authoring routinely turns raw papers into flawed tasks that leak hints, expose answers in workspace files, or ship broken graders.
Given a verified paper bundle $P_i$ and its subdiscipline base image $\mathcal{B}_{d(i)}$, Module~2 (\tbuilder; Figure~\ref{fig:framework}B--C, bottom) synthesizes a five-part task tuple built \texttt{FROM} $\mathcal{B}_{d(i)}$:
\begin{equation}
    E_i = \operatorname{Synthesize}\!\big(P_i,\; \mathcal{B}_{d(i)}\big) = \big(x_i,\; \mathcal{D}_i^{\text{solv}},\; \rho_i,\; s_i^{\text{ref}},\; V_i\big),
    \label{eq:harbor_tuple}
\end{equation}
comprising a blind English prompt $x_i$, solver-visible primary inputs $\mathcal{D}_i^{\text{solv}}$, a dual-container runtime specification $\rho_i$, an offline reference oracle $s_i^{\text{ref}}$, and an isolated grader $V_i$ (Harbor v1.4 package layouts and runtime contracts appear in Appendix~\ref{app:contracts}).
At runtime, a command-line solver agent operates inside the sealed solver container by executing shell commands, writing scripts, reading neutrally named inputs mounted from \texttt{environment/data/} at \texttt{/app/data/}, and producing declared output \texttt{artifacts}, whereas \texttt{tests/} and withheld ground truth mount exclusively at \texttt{/tests/} inside the separate verifier container.
To eliminate single-pass errors, \tbuilder separates design, authoring, auditing, and repair across four privilege-isolated roles in a closed loop.

\paragraph{Design and authoring (\texttt{Planner} and \texttt{Writer}).}
Decoupling scientific scoping from code authoring locks data boundaries and grading provenance before implementation: \texttt{Planner} and \texttt{Reviewer} hold read-only access over $P_i$ and draft artifacts, whereas \texttt{Writer} and \texttt{Repair} hold write privileges scoped to the task package.
Read-only \textbf{\texttt{Planner}} inspects $P_i$ (given $\mathcal{B}_{d(i)}$'s open-source toolchain) to specify core claims, blind problem objectives, file-level \texttt{data\_split} rules, and provenance-backed metric anchors and shaping parameters (\S\ref{sec:scoring_math}; Appendix~\ref{app:contracts}).
\textbf{\texttt{Writer}} translates this specification into a draft atop $\mathcal{B}_{d(i)}$, authoring the blind prompt $x_i$ and container specification $\rho_i$, packaging neutrally named primary inputs $\mathcal{D}_i^{\text{solv}}$, migrating author scripts into an offline open-source oracle $s_i^{\text{ref}}$, caching niche dependencies locally, and implementing the isolated grader $V_i$.
This structured handoff yields a traceable candidate $E_i$ ready for independent verification.

\paragraph{Two-stage acceptance gate (\texttt{Reviewer} and offline QA).}
Static inspection and live execution catch orthogonal bugs: static audits detect subtle leakage and hints that still compile, while live runs expose crashes, missing offline packages, and unsolvable metrics.
Every draft therefore enters two gates.
First, a fresh read-only \textbf{\texttt{Reviewer}}---running in a clean context isolated from \texttt{Writer}'s and \texttt{Repair}'s trajectories so it judges only the materialized files on disk---audits the draft against the original paper bundle $P_i$, the locked \texttt{Planner} inventory, and 25 executable rules across four domains (Table~\ref{tab:rubric_summary}; Appendix~\ref{app:rubric}) to enforce scientific rigor, \texttt{NO-LEAK} hygiene, and anti-relaxation invariants.
In particular, \texttt{Reviewer} rejects any draft or repair that shrinks the extrapolation margin $a$ (\S\ref{sec:scoring_math}), weakens baselines, or drops failing regimes (Rules~2 and~11--13), and explicitly documents the independent scientific judgment required beyond formula translation (Rule~4).
Second, \emph{offline dual-container QA} executes both containers without network access to certify that an empty submission scores zero ($V_i(\emptyset) = 0$) and the migrated oracle reaches the paper band ($V_i(s_i^{\text{ref}}) \in [0.8, 1.0]$, writing $V_i(s_i^{\text{ref}})$ for the verifier score of the declared artifacts emitted by executing $s_i^{\text{ref}}$ inside the solver container).
Non-empty trivial-baseline anchoring ($v_{\text{starter}}$) and perturbation resistance rely on static \texttt{Reviewer} auditing (Rules~10--12), while the evaluation protocol (\S\ref{sec:eval_protocol}) specifies automated executable baseline and perturbation probes for pre-benchmarking validation.

\paragraph{Artifact-scoped refinement (\texttt{Repair}).}
On any failure, captured diagnostics and container logs route to \textbf{\texttt{Repair}} under a bounded retry cap (\texttt{fail} $\to$ \texttt{fix}), with non-converging candidates discarded and resampled from the convertible pool.
Every repair cycle unconditionally re-triggers a fresh \texttt{Reviewer} audit followed by offline dual-container QA---or escalates to \texttt{Writer} when structural regeneration is needed---ensuring that no runtime or semantic patch bypasses static leakage and scoring checks.
Iterating until both gates pass cleanly on the final package ensures that only audited, runnable tasks advance to sealed evaluation.

\begin{table*}[t]
\centering
\footnotesize
\caption{
\textbf{Summary of the 25 orthogonal rubric criteria enforced by \texttt{Reviewer} during environment synthesis.}
The four functional domains organize blocking audit invariants across scientific alignment, privacy, scoring, and runtime security (complete 25-rule specification in Appendix~\ref{app:rubric}).
}
\label{tab:rubric_summary}
\begingroup
\setlength{\tabcolsep}{4.5pt}
\renewcommand{\arraystretch}{1.10}
\begin{tabularx}{\textwidth}{@{}>{\RaggedRight\arraybackslash}p{3.25cm} c >{\RaggedRight\arraybackslash}p{3.2cm} >{\RaggedRight\arraybackslash}X@{}}
\toprule
\textbf{Functional Domain} & \textbf{Rules} & \textbf{Audit Scope} & \textbf{Core Scientific \& Engineering Invariants} \\
\midrule
I. Scientific Alignment \& Essential Difficulty & 5 &
Core claims, modeling rigor, outcome grading &
Cover $\ge 1$ core experimental claim end-to-end; ensure difficulty stems from scientific modeling or numerical inference rather than formatting traps; evaluate final deliverables while permitting any valid method. \\
\addlinespace[2pt]
II. Provenance Privacy \& Data Partitioning & 4 &
Anonymization, file split, root anti-cheat &
Scrub bibliographic and repository identifiers; retain only primary task inputs while stripping author-computed summary tables and withholding ground truth from the solver. \\
\addlinespace[2pt]
III. Metric Provenance \& Continuous Scoring & 7 &
Metric provenance, dual bounds, \mbox{min-score} &
Trace every metric to published protocols and author code; enforce $[0, 1]$ dual-anchored scoring ($0$ baseline, $[0.8, 1.0]$ paper band) under validity-gated bottleneck aggregation (Equation~\eqref{eq:bottleneck_min}) and offline oracle solvability. \\
\addlinespace[2pt]
IV. Contract Clarity \& Runtime Security & 9 &
Prompt--verifier parity, offline security &
Provide a self-contained, hint-free specification with 1-to-1 prompt--verifier alignment, deterministic offline execution atop $\mathcal{B}_d$, and zero exfiltration or runtime security risks. \\
\bottomrule
\end{tabularx}
\endgroup
\end{table*}

\subsection{Module 3: Four-Layer Anti-Leakage Isolation}
\label{sec:isolation}

Even an audited task is easily gamed if a \texttt{root}-privileged solver can read author-computed tables, inspect hidden grading files, or search published results online---shortcuts that single-container file permissions cannot stop.
Module~3 closes these paths through four layered defenses across data, prompts, containers, and networking (Figure~\ref{fig:framework}D, top).
First, \textbf{semantic data partitioning (\texttt{data\_split})} places only unprocessed observations or primary problem inputs under neutral filenames in $\mathcal{D}_i^{\text{solv}}$, stripping author-computed summary tables, cluster labels, and predictions while withholding evaluation targets.
Second, \textbf{provenance and joint anti-hint anonymization} scrubs titles, authors, journals, DOIs, URLs, and host paths from solver-visible files while jointly auditing each experiment's prompt, public evaluation specification, and visible data notes so no solving recipe leaks through metric definitions or background context.
In combination, these workspace defenses strip paper identity and pre-computed answers before execution begins.

Because \texttt{root} access exposes everything inside the solver container and outbound networks enable online lookup, Module~3 backs workspace hygiene with two runtime boundaries.
Third, \textbf{separate verifier container isolation} establishes a physical dual air-gap: $s_i^{\text{ref}}$, hidden targets, and $V_i$ never enter solver image layers, build contexts, or filesystems, and the two containers exchange only declared output artifacts after solving ends (Appendix~\ref{app:contracts}).
Fourth, \textbf{sealed offline execution} enforces \texttt{net=none} atop locally cached dependencies, eliminating outbound network access during execution.
Together, these four layers pair hard container and network boundaries against runtime exfiltration with audited workspace defenses against local leakage.

\paragraph{Threat model and isolation boundary.}
To make these guarantees explicit, we separate three enforcement tiers.
First, \emph{hard OS and container boundaries} (\texttt{net=none} and physical solver/verifier container separation) structurally prevent a \texttt{root}-privileged solver from accessing \texttt{/tests/}, hidden targets, or external networks during solving; under \texttt{[verifier].\allowbreak environment\_mode = "separate"}, Rule~9 (\texttt{do\_not\_modify\_enforced}) applies where the Harbor runner transfers protected files or runner-computed input checksums across the declared artifact boundary.
Second, \emph{LLM-audited workspace hygiene} (\texttt{data\_split}, source anonymization, and metadata scrubbing across text and binary scientific files such as \texttt{.h5}/\texttt{.nc}/\texttt{.fits}/\texttt{.tif}) mitigates in-workspace leakage, paired with the empirical leakage controls defined in \S\ref{sec:eval_protocol}.
By contrast, host kernel vulnerabilities lie outside the container threat model, whereas parametric pre-training memorization of published NCS papers and domain quasi-identifiers remain residual risks addressed via cutoff-stratified evaluation (\S\ref{sec:eval_protocol}, \S\ref{sec:conclusion}).
Third, across the \emph{verifier artifact trust boundary}, passive declarative deliverables differ from executable scripts or serialized models: any verifier invoking solver-supplied code must block unsafe deserialization and isolate execution from hidden truth and reward files (Appendix~\ref{app:contracts}), with uniform privilege-hardening audits serving as an active pre-benchmarking gate.

\subsection{Module 4: Paper-Anchored Continuous Outcome Verification}
\label{sec:scoring_math}

Once Module~3 delivers blind artifacts to the isolated verifier, standard grading still fails for empirical science: binary checks erase partial progress on inverse problems, raw metrics span incompatible units across 56 disciplines, and simple averages let agents neglect hard regimes.
Module~4 addresses all three failure modes by mapping stochastic, multi-regime deliverables onto a standardized $[0, 1]$ bottleneck reward anchored to published paper results (Figure~\ref{fig:framework}D, bottom).

\paragraph{Dual-anchor normalization with stochasticity-tolerant headroom.}
Comparing metrics across fields requires task-grounded $[0, 1]$ endpoints, yet setting the published estimate $v_{\text{paper}}$ directly to $1.0$ would penalize benign stochasticity (random seeds, solver initializations, Monte Carlo draws) and leave no headroom for stronger methods.
Consider a synthesized task $E_i$ comprising $K \ge 1$ coupled experimental regimes (indexed locally by $k \in \{1,\dots,K\}$, distinct from the paper-level claim index in \S\ref{sec:dataset_screening}), where regime $k$ tracks $M_k \ge 1$ metrics.
Each metric $m \in \{1,\dots,M_k\}$ is anchored to three paper-grounded quantities: a trivial/empty baseline $v_{\text{starter}}$ (score $0$), the published value $v_{\text{paper}}$, and the theoretical extremum $B$---written $B_{\text{upper}}$ ($+\infty$ if unbounded) for higher-is-better metrics and $B_{\text{lower}}$ ($-\infty$ if unbounded) for lower-is-better metrics.
\texttt{Planner} selects a metric-specific extrapolation margin $a \in (0.1, 0.25]$ (default $a = 0.2$, never back-fitted from reference scores) to define an idealized full-score target $\text{sota}$ clamped by $B$.
An observed value $x$ computed directly by $V_i$ from submitted deliverables maps to its per-metric normalized score $s_{k,m} = \phi_{\text{up}}(x) \in [0, 1]$ for \emph{higher-is-better} metrics under strict ordering $v_{\text{starter}} < v_{\text{paper}} \le B_{\text{upper}}$ via
\begin{equation}
    \text{sota} = \min\!\Big(v_{\text{paper}} + a\big(v_{\text{paper}} - v_{\text{starter}}\big),\; B_{\text{upper}}\Big),
    \quad
    \phi_{\text{up}}(x) = \operatorname{clip}\!\left(\frac{x - v_{\text{starter}}}{\text{sota} - v_{\text{starter}}},\; 0,\; 1\right),
    \label{eq:score_higher}
\end{equation}
and symmetrically for \emph{lower-is-better} metrics under $B_{\text{lower}} \le v_{\text{paper}} < v_{\text{starter}}$, $s_{k,m} = \phi_{\text{low}}(x) \in [0, 1]$:
\begin{equation}
    \text{sota} = \max\!\Big(v_{\text{paper}} - a\big(v_{\text{starter}} - v_{\text{paper}}\big),\; B_{\text{lower}}\Big),
    \quad
    \phi_{\text{low}}(x) = \operatorname{clip}\!\left(\frac{v_{\text{starter}} - x}{v_{\text{starter}} - \text{sota}},\; 0,\; 1\right).
    \label{eq:score_lower}
\end{equation}
Strict anchor ordering guarantees positive denominators (null or invariant controls use error scoring or feasibility gates below), while outputs worse than the baseline score $0$.
Across $a \in (0.1, 0.25]$, because clamping always keeps $\text{sota}$ between $v_{\text{paper}}$ and the unclamped target, reproducing $v_{\text{paper}}$ under Equations~\eqref{eq:score_higher} and~\eqref{eq:score_lower} is guaranteed to score in $[1/(1+a), 1] \subseteq [0.8, 1.0]$---equaling $1/(1+a) \in [0.80, 10/11)$ ($\approx 0.909$ upper limit; $0.8333$ at $a = 0.2$) when unclamped and reaching $1.0$ at $v_{\text{paper}} = B$.
Clamping compresses upward headroom whenever $v_{\text{paper}}$ lies near $B$ (e.g., $\text{ARI} = 1.0$ in Appendix~\ref{app:cases}, Case~2); otherwise, $a$ trades off room to exceed published results against tolerance for benign downward variance within the $[0.8, 1.0]$ paper band.

\paragraph{Power-law accuracy-error scoring.}
When a task estimates, predicts, or reconstructs a quantitative scientific target $r$ directly (parameters, fields, or trajectories) rather than optimizing an extrinsic scalar metric, ideal reproduction is zero error.
Verification computes a non-negative error $e(\hat{r}, r) \ge 0$ between the submitted estimate $\hat{r}$ and target $r$, choosing an absolute, $\epsilon$-regularized relative, or logarithmic form to match physical units, numerical scale, near-zero behavior ($r \approx 0$), and cross-scale precision.
Normalizing this error against a documented simple domain baseline $e_{\text{base}} > 0$ generalizes Equation~\eqref{eq:score_lower}'s ideal zero-error target ($B_{\text{lower}} = \text{sota} = 0$) to power-law shaping $\phi_{\text{acc}}(e) \in [0, 1]$:
\begin{equation}
    s_{k,m} = \phi_{\text{acc}}(e) = \max\!\left(0,\; 1 - \left(\frac{e}{e_{\text{base}}}\right)^{\!b}\right),
    \qquad b \in (0, 1].
    \label{eq:accuracy_error}
\end{equation}
Every error metric must independently justify its exponent $b \in (0, 1]$---including the linear case $b = 1$, which is never applied by default.
Because $b \in (0, 1)$ creates a steep negative slope as $e \to 0^+$ and the reference oracle's score $\phi_{\text{acc}}(e_{\text{ref}})$ depends directly on $e_{\text{base}}$, smaller $b$ expands near-zero score resolution for precision-critical targets (separating tiny errors that linear $b = 1$ compresses near $1.0$), whereas larger $b$ accommodates measurement noise or stochasticity, placing $\phi_{\text{acc}}(e_{\text{ref}}) \in [0.8, 1.0]$ whenever the oracle error satisfies $e_{\text{ref}} \le 0.2^{1/b} e_{\text{base}}$ (e.g., $e_{\text{ref}} \le 0.20\,e_{\text{base}}$ at $b = 1$ versus $0.04\,e_{\text{base}}$ at $b = 0.5$).
During synthesis QA, if \texttt{Reviewer} finds that scientifically flawed outputs still score highly, \texttt{Repair} recalibrates the error definition, baseline, exponent $b$, or aggregation prior to certification---never post-hoc during evaluation and never by relaxing standards to inflate reference scores.

\paragraph{Validity-gated bottleneck aggregation and stochasticity handling.}
Because empirical claims span $K \ge 1$ coupled regimes or experimental dimensions---each tracked by $M_k \ge 1$ normalized metrics $\{s_{k,m}\}_{m=1}^{M_k}$---unconstrained averaging across experiments lets agents sacrifice hard or low signal-to-noise regimes while inflating mean reward.
\sys instead combines per-experiment aggregation $\mathcal{A}_k$ (defaulting to $\min_m s_{k,m}$, with task-justified intra-experiment adjustments when approved by \texttt{Reviewer}) with a hard contract/feasibility gate $\mathbb{I}_{\text{valid}}(\hat{s}) \in \{0, 1\}$ and cross-experiment bottleneck minimization, defining the scalar reward returned by verifier $V_i$ (Equation~\eqref{eq:harbor_tuple}) for a candidate submission $\hat{s}$:
\begin{equation}
    S_k = \mathcal{A}_k(s_{k,1},\dots,s_{k,M_k}) \;\; \big(\text{default: }\min_{m \in \{1,\dots,M_k\}} s_{k,m}\big),
    \qquad
    V_i(\hat{s}) = S_{\text{total}} = \mathbb{I}_{\text{valid}}(\hat{s}) \cdot \min_{k \in \{1,\dots,K\}} S_k.
    \label{eq:bottleneck_min}
\end{equation}
Within each experiment $k$, $\mathcal{A}_k$ defaults to $\min_m s_{k,m}$ to block metric cherry-picking while permitting experiment-specific aggregation (such as arithmetic or weighted averages across complementary sub-metrics or noisy multi-condition trials) when justified by experimental structure and verified by \texttt{Reviewer}; across coupled experiments, $\min_k S_k$ always enforces regime-level accountability recorded in \texttt{scores.json} (Rule~16).
Here $\mathbb{I}_{\text{valid}}(\hat{s})$ zeros out the score upon missing or malformed files, \texttt{NaN} outputs, read-only input modifications (Rule~9), or failed exact physical invariants (such as matrix unitarity and state normalization in \S\ref{sec:case_studies_walkthrough}, Figure~\ref{fig:case_studies_visual}b); when valid, any experiment failing to beat its baseline still collapses $S_{\text{total}}$ to $0$ (Appendix~\ref{app:cases}, Cases~2 and~4).
To ensure bottleneck aggregation never demands physically contradictory goals, \texttt{Reviewer} verifies \emph{mutual full-score compatibility}: all metric ceilings within and across coupled experiments must be simultaneously achievable by one valid submission (never pairing incompatible Pareto optima as joint $1.0$ targets, though $s_i^{\text{ref}}$ need not reach $1.0$).
Determinism refers to programmatic grading by $V_i$ given fixed verification seeds and submitted artifacts (eliminating LLM-judge variance), whereas stochastic solver algorithms (e.g., MCMC or SGD) are accommodated through tolerance-aware metric design and the $[0.8, 1.0]$ paper-band margin.

\paragraph{Evaluation strictness versus RLVR reward shaping.}
Although cross-experiment bottleneck minimums in Equation~\eqref{eq:bottleneck_min} prevent regime cherry-picking during benchmarking and certification, they can induce zero-variance exploration plateaus early in RLVR on many-experiment tasks (e.g., 55 perturbation conditions organized into 14 experiment groups in Appendix~\ref{app:cases}, Case~4) whenever one noisy regime remains clipped at zero, and can obscure partial multi-regime progress if reported alone.
Because Rule~16 (Appendix~\ref{app:rubric}) unconditionally persists every per-metric and per-experiment score in \texttt{scores.json} alongside the scalar bottleneck reward in \texttt{reward.txt}, RLVR post-training can explore shaped or curriculum objectives (such as soft-min or annealed mean-plus-min mixtures) and benchmarking can pair strict $S_{\text{total}}$ with regime-level diagnostics while retaining Equation~\eqref{eq:bottleneck_min} as the canonical certification score (\S\ref{sec:eval_protocol}).
Having defined all four modules (\S\ref{sec:base_images}--\ref{sec:scoring_math}), we next audit the empirical profile and synthesis telemetry of all 3,391 \sys environments, walk through contrasting case studies, and specify our evaluation protocol in \S\ref{sec:experiments}.

%% file: section/experiments.tex
\section{Environment Audit, Rollout Telemetry, Case Studies, and Evaluation Protocol}
\label{sec:experiments}
\suppressfloats[t]

With \sys's four-module pipeline defined (\S\ref{sec:method}), we audit the compiled suite at scale, profile offline agent rollout trajectories, illustrate how the modules compose in practice, and specify our standardized evaluation protocol.
\S\ref{sec:task_analysis} profiles disciplinary coverage, primary data footprints, base-image reuse, and closed-loop repair activity across all 3,391 synthesized \sys environments spanning 55 subdisciplines;
\S\ref{sec:rollout_analysis} profiles scored offline rollout trajectories under a uniform harness---measuring tool-call horizon, clean token length, reasoning share, and score-stratified execution duration versus deterministic verification;
\S\ref{sec:case_studies_walkthrough} traces end-to-end execution across contrasting observational and theoretical case studies;
and \S\ref{sec:eval_protocol} specifies the standardized benchmarking harness, cutoff-stratified split design, and RLVR reward-shaping protocol for evaluating and training agents on \sys.

\subsection{Structural Audit of the 3,391 Synthesized \sys Environments}
\label{sec:task_analysis}
\suppressfloats[t]

\begin{figure}[t]
    \centering
    \includegraphics[width=0.99\linewidth]{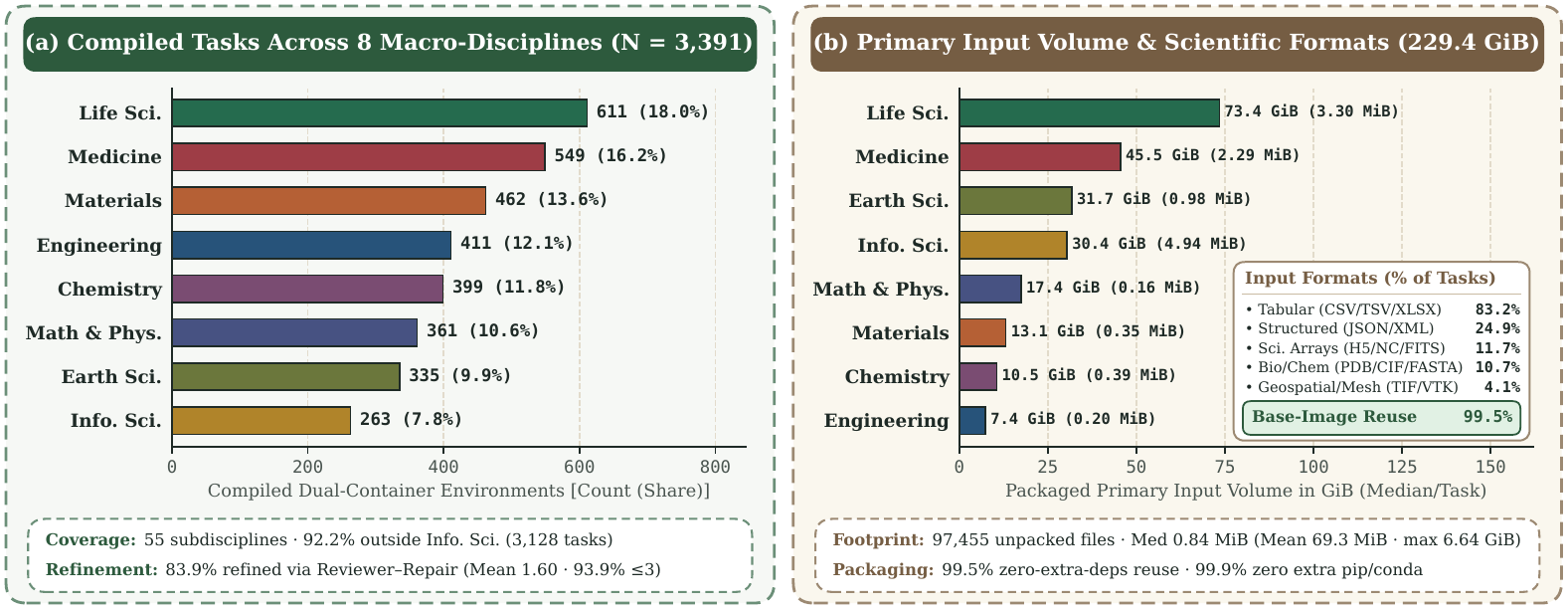}
    \caption{
    \textbf{Structural profile of the 3,391 compiled \sys environments across 8 macro-disciplines and 55 subdisciplines.}
    \textbf{(a)}~Compiled dual-container environment counts and shares across all 8 macro-disciplines (55 populated fields; 92.2\% outside Information Sciences; 83.9\% refined via closed-loop \texttt{Reviewer}--\texttt{Repair} builds).
    \textbf{(b)}~Packaged primary input volume (229.4~GiB total across 97,455 unpacked files), prevalence across all five scientific format families, and 99.5\% zero-extra-dependency base-image reuse across \sys builds.
    }
    \label{fig:task_analysis}
\end{figure}

We audit all \textbf{3,391} synthesized dual-container \sys environments spanning \textbf{55 subdisciplines} across all 8 macro-disciplines (\textbf{92.2\%} outside Information Sciences, built atop 56 pre-compiled base images) to characterize disciplinary coverage, primary input footprints, and runtime self-containment.
Across macro-disciplines, environment counts range from \textbf{263} in Information Sciences (7.8\%, 5 fields) and \textbf{335} in Earth Sciences (9.9\%, 5 fields) to \textbf{549} in Medicine (16.2\%, 9 fields) and \textbf{611} in Life Sciences (18.0\%, 9 fields).
Table~\ref{tab:task_analysis} breaks down disciplinary shares, primary data scale, base-image reuse, and empirical \texttt{Sage-S2.1-Flash} rollout difficulty across all eight macro-disciplines, while Figure~\ref{fig:task_analysis} visualizes the structural synthesis profile.

\paragraph{Primary input footprint and format diversity.}
Mirroring the scale of real empirical datasets, solver containers package \textbf{229.4~GiB} of primary inputs across 97,455 unpacked solver-visible files inside \texttt{environment/data/}, exhibiting an $83\times$ heavy-tailed skew between mean (69.3~MiB) and median (0.84~MiB) task volume (median 4.0 files, IQR 0.04--12.99~MiB, up to 6.64~GiB for high-resolution microscopy imaging datasets; Figure~\ref{fig:task_analysis}b).
Beyond homogeneous CSV exercises, these inputs span five scientific format families---tabular measurements (\texttt{.csv}/\texttt{.tsv}/\texttt{.xlsx}, 83.2\% of tasks), structured metadata (\texttt{.json}/\texttt{.xml}, 24.9\%), multidimensional arrays (\texttt{.h5}/\texttt{.nc}/\texttt{.npy}/\texttt{.mat}/\texttt{.fits}, 11.7\%), biological and chemical structures (\texttt{.fasta}/\texttt{.pdb}/\texttt{.cif}/\texttt{.sdf}/\texttt{.vcf}, 10.7\%), and geospatial or mesh records (\texttt{.tif}/\texttt{.shp}/\texttt{.vtk}/\texttt{.nii}, 4.1\%).

\begin{table*}[t]
\centering
\footnotesize
\caption{
\textbf{Cross-disciplinary profile of the 3,391 compiled \sys environments and empirical \texttt{Sage-S2.1-Flash} difficulty distribution across all 8 macro-disciplines.}
Left columns characterize the 3,391 compiled environments (55 populated subdisciplines): \emph{Share} (percentage of 3,391), \emph{Raw Data} (total / median packaged input), and \emph{Reuse} (zero extra \texttt{deps/} atop discipline base images).
Right columns report empirical task difficulty from multi-run offline evaluations of \texttt{Sage-S2.1-Flash} across evaluated tasks (\S\ref{sec:rollout_analysis}), partitioned by per-task mean score into \emph{Hard} ($\text{mean} < 0.3$), \emph{Med.} ($0.3 \le \text{mean} \le 0.8$), and \emph{Easy} ($\text{mean} > 0.8$).
}
\label{tab:task_analysis}
\setlength{\tabcolsep}{5.2pt}
\renewcommand{\arraystretch}{1.08}
\begin{adjustbox}{max width=\textwidth}
\begin{tabular}{@{}l r r r r r @{\hspace{1.1em}} r r r@{}}
\toprule
& \multicolumn{5}{c}{\textbf{Compiled Environments (3,391)}} & \multicolumn{3}{c}{\makecell[c]{\textbf{Empirical Difficulty}\\\textbf{(\texttt{Sage-S2.1-Flash})}}} \\
\cmidrule(lr){2-6}\cmidrule(l){7-9}
\textbf{Macro-Discipline}
& \textbf{Fields}
& \textbf{Tasks}
& \textbf{Share}
& \makecell[r]{\textbf{Raw Data}\\\textbf{Tot.\ (Med.)}}
& \textbf{Reuse}
& \makecell[r]{\textbf{Hard}\\\textbf{($<0.3$)}}
& \makecell[r]{\textbf{Med.}\\\textbf{($0.3$--$0.8$)}}
& \makecell[r]{\textbf{Easy}\\\textbf{($>0.8$)}} \\
\midrule
Life Sciences          &  9 & 611 & 18.0\% & 73.4~GiB (3.30~MiB) &  99.0\% & 20.7\% & 45.5\% & 33.8\% \\
Medicine               &  9 & 549 & 16.2\% & 45.5~GiB (2.29~MiB) &  99.6\% & 13.4\% & 41.8\% & 44.8\% \\
Materials Science      &  7 & 462 & 13.6\% & 13.1~GiB (0.35~MiB) &  99.1\% & 10.5\% & 31.2\% & 58.3\% \\
Engineering            &  8 & 411 & 12.1\% &  7.4~GiB (0.20~MiB) &  99.8\% & 10.1\% & 31.9\% & 58.1\% \\
Chemistry              &  6 & 399 & 11.8\% & 10.5~GiB (0.39~MiB) &  99.7\% &  8.7\% & 33.5\% & 57.8\% \\
Mathematics \& Physics &  6 & 361 & 10.6\% & 17.4~GiB (0.16~MiB) &  99.7\% & 18.2\% & 44.5\% & 37.2\% \\
Earth Sciences         &  5 & 335 &  9.9\% & 31.7~GiB (0.98~MiB) & 100.0\% &  8.3\% & 39.4\% & 52.2\% \\
Information Sciences   &  5 & 263 &  7.8\% & 30.4~GiB (4.94~MiB) &  98.9\% & 12.8\% & 48.1\% & 39.1\% \\
\midrule
\rowcolor{ourrow}
\textbf{\sys (Overall)} & \textbf{55} & \textbf{3,391} & \textbf{100.0\%} & \textbf{229.4~GiB (0.84~MiB)} & \textbf{99.5\%} & \textbf{13.6\%} & \textbf{39.6\%} & \textbf{46.8\%} \\
\bottomrule
\end{tabular}
\end{adjustbox}
\end{table*}

\paragraph{Base-image reuse, multi-language coverage, and closed-loop synthesis activity.}
Despite this cross-disciplinary format diversity, Module~1's pre-compiled base images (\S\ref{sec:base_images}) cover nearly all runtime dependencies across compiled builds: \textbf{99.5\%} (3,373 / 3,391; 98.9\%--100.0\% across macro-disciplines; Table~\ref{tab:task_analysis}, Figure~\ref{fig:task_analysis}b) build cleanly \texttt{FROM} their base image with \emph{zero} extra offline \texttt{deps/} bundles, and \textbf{99.9\%} (3,386 / 3,391) require zero additional \texttt{pip}, \texttt{conda}, or system package-manager installations inside \texttt{environment/Dockerfile}.
Migrated reference oracles span Python (3,040; 89.6\%), R (160; 4.7\%), C/C++/Fortran (18), GNU Octave (5; 0.15\%, migrated from MATLAB), Julia (1), and other shell-orchestrated domain workflows (167), all executing within standardized single-node resource budgets (median 4~CPUs, 8~GiB RAM, and 900~s verifier timeout) with concise, method-hidden prompts (median 636~words) and a median of 2.0 declared artifact paths per task (8,928 declared artifacts across \texttt{.json}, \texttt{.csv}, \texttt{.tsv}, \texttt{.npy}/\texttt{.npz}, \texttt{.nc}, \texttt{.cif}, and executable scripts).
Closed-loop telemetry across $n = 3{,}390$ traced builds further shows that \textbf{only 16.1\%} (546) pass both the 25-rule \texttt{Reviewer} audit and offline dual-container QA on the first attempt, while \textbf{83.9\%} (2,844) require $\ge 1$ \texttt{Repair} cycle (mean 1.60 repairs and 1.89 \texttt{Reviewer} audits, peaking in Earth Sciences at 91.6\% and Engineering at 91.2\%), with \textbf{93.9\%} converging within $\le 3$ repairs.

\paragraph{Publisher provenance.}
By publisher family, \sys concentrates in \emph{Nature} (2,230; 65.8\%) and \emph{Cell} (1,151; 33.9\%)---99.7\% combined---leaving 10 \emph{Science} tasks (0.3\%), a $5.6\times$ share reduction relative to \emph{Science}'s 1.6\% link-bearing intake share (Table~\ref{tab:corpus_summary}); the 3,391 compiled environments derive from 3,334 unique source DOIs (57 papers contributing paired tasks across two subdisciplines), for which full publisher metadata dates are resolved to construct cutoff-stratified evaluation splits (\S\ref{sec:eval_protocol}).

\subsection{Offline Rollout Characteristics}
\label{sec:rollout_analysis}
\suppressfloats[t]

\begin{figure}[t]
    \centering
    \includegraphics[width=0.99\linewidth]{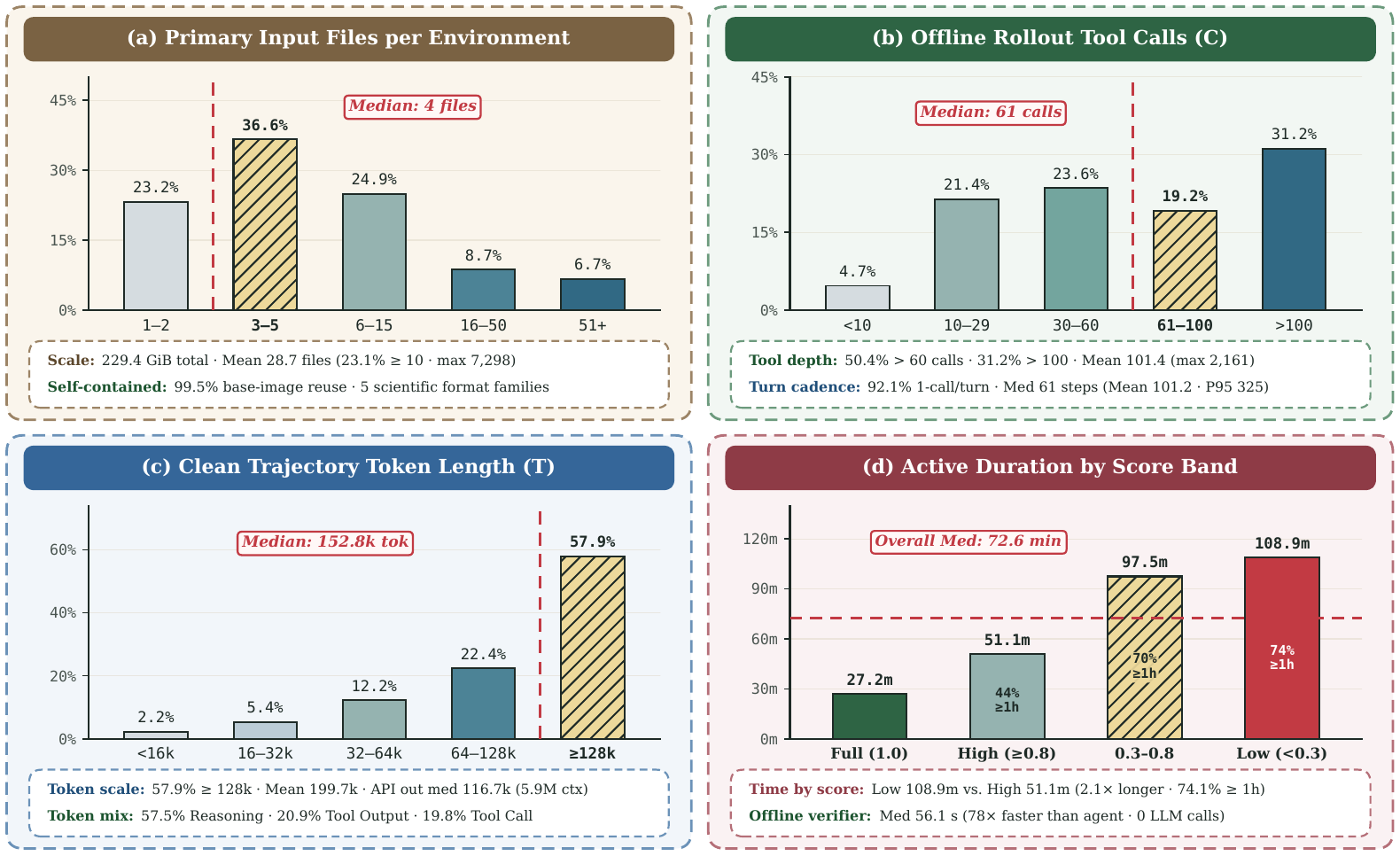}
    \caption{
    \textbf{Distributional profiles of compiled \sys environments and scored offline rollouts under the Harbor harness (defaulting to \texttt{Sage-S2.1-Flash}).}
    \textbf{(a)}~Primary input files packaged per environment (\texttt{environment/data/});
    \textbf{(b)}~structured tool calls ($C$);
    \textbf{(c)}~clean model-visible trajectory tokens ($T$, \texttt{o200k\_base});
    \textbf{(d)}~active agent execution duration by achieved score band (\emph{Full} is a subset of \emph{High}) versus offline verification.
    Dashed coral lines mark overall medians; median and mean summary statistics appear in Table~\ref{tab:rollout_stats}.
    }
    \label{fig:rollout_analysis}
\end{figure}

Having audited the compiled environment suite, we next ask: do \sys environments induce genuine multi-step scientific research rather than short code completions?
To quantify both workspace complexity and execution burden, we profile our compiled environments alongside their scored offline rollouts under our uniform Harbor harness (defaulting to \texttt{Sage-S2.1-Flash}; Figure~\ref{fig:rollout_analysis}, Table~\ref{tab:rollout_stats}), stripping inline base64 image payloads, duplicate container wrappers, and auxiliary subagent sidechains before computing clean model-visible trajectory tokens $T$ (\texttt{o200k\_base}).

\begin{table*}[t]
\centering
\footnotesize
\caption{
\textbf{Summary statistics of compiled \sys environments and scored offline rollouts under the Harbor harness (defaulting to \texttt{Sage-S2.1-Flash}).}
Reported inside the sealed Harbor runtime (Median / Mean; $^\dagger$traced builds; API context reflects a 79.4\% prompt cache hit rate).
}
\label{tab:rollout_stats}
\setlength{\tabcolsep}{4.2pt}
\renewcommand{\arraystretch}{1.08}
\begin{adjustbox}{max width=\textwidth}
\begin{tabular}{@{}lr@{\hspace{0.9em}}c@{\hspace{0.9em}}lr@{\hspace{0.9em}}c@{\hspace{0.9em}}lr@{}}
\toprule
\multicolumn{2}{c}{\textbf{Compiled Env.\ (3,391)}} & & \multicolumn{2}{c}{\textbf{Offline Rollout Horizon}} & & \multicolumn{2}{c}{\textbf{Token Scale \& Verification}} \\
\cmidrule{1-2}\cmidrule{4-5}\cmidrule{7-8}
\textbf{Metric} & \textbf{Med.\ / Mean} & & \textbf{Metric} & \textbf{Med.\ / Mean} & & \textbf{Metric} & \textbf{Med.\ / Mean} \\
\midrule
Primary input files           & 4.0 / 28.7  & & Active agent duration (min)         & 72.6 / 92.8  & & Clean log tokens $T$ (k)            & 152.8 / 199.7 \\
Primary input volume (MiB)    & 0.84 / 69.3 & & Dialogue interaction steps ($M$)    & 61.0 / 101.2 & & API generated output (k)            & 116.7 / 157.8 \\
Prompt length (words)         & 636 / 646   & & Structured tool calls ($C$)         & 61.0 / 101.4 & & API total context (M)               & 5.92 / 17.12 \\
Declared artifacts            & 2.0 / 2.63  & & Tool calls, $\text{score} \ge 0.8$  & 44.0 / 77.0  & & Clean tok., $\text{score} \ge 0.8$ (k) & 107.8 / 144.2 \\
Repair cycles$^\dagger$       & 1.0 / 1.60  & & Agent dur., $\text{score} \ge 0.8$ (min) & 51.1 / 71.9  & & Offline verifier latency (s)        & 56.1 / 527.7 \\
\bottomrule
\end{tabular}
\end{adjustbox}
\end{table*}

\paragraph{Offline rollouts demand hour-scale, reasoning-dense scientific horizons.}
Across scored offline rollouts under our Harbor harness (defaulting to \texttt{Sage-S2.1-Flash}; Figure~\ref{fig:rollout_analysis}b--c, Table~\ref{tab:rollout_stats}), agents issue a median of 61.0 structured tool calls (mean 101.4, P95 325, max 2,161; 50.4\% exceeding 60 calls and 31.2\% exceeding 100) over 61.0 dialogue steps (mean 101.2), reaching 152.8k clean trajectory tokens (mean 199.7k, P95 502.2k; 57.9\% $\ge 128$k) alongside 116.7k API output tokens and 5.92M cumulative context tokens (79.4\% prompt cache hit rate).
Explicit scientific reasoning dominates pooled clean trajectory text at 57.5\% (55.3\% on high-score runs), paired with balanced tool outputs (20.9\%) and tool calls (19.8\%), while 92.1\% of assistant turns emit a single structured tool call ($\approx 2.3$k clean tokens/call), confirming that \sys couples prolonged derivation and error diagnosis with iterative numerical programming.

\paragraph{Score-stratified latency confirms real difficulty while deterministic grading stays fast.}
Active container execution reaches a median of 72.6~min (mean 92.8~min, P95 238.2~min; 57.0\% $\ge 1$~h and 13.4\% $\ge 3$~h; Figure~\ref{fig:rollout_analysis}d).
Lower-scoring attempts run substantially longer than successful ones: low-score ($\text{score} < 0.3$; median 108.9~min, 74.1\% $\ge 1$~h, 214.0k clean tokens) and partial-score ($0.3 \le \text{score} < 0.8$; median 97.5~min, 69.6\% $\ge 1$~h, 213.4k tokens) runs take $1.9$--$2.1\times$ longer than high-score successes ($\text{score} \ge 0.8$; median 51.1~min, 43.7\% $\ge 1$~h, 107.8k tokens) and up to $4.0\times$ longer than full-score runs ($\text{score} = 1.0$; median 27.2~min).
Across multi-run evaluations of \texttt{Sage-S2.1-Flash} (Table~\ref{tab:task_analysis}), empirical task difficulty spans 13.6\% hard ($\text{mean} < 0.3$), 39.6\% medium ($0.3 \le \text{mean} \le 0.8$), and 46.8\% easy ($\text{mean} > 0.8$)---with the largest non-easy shares in Life Sciences (20.7\% hard, 45.5\% medium) and Mathematics \& Physics (18.2\% hard, 44.5\% medium)---indicating that low scores reflect genuine modeling obstacles rather than premature environment crashes.
Despite these hour-scale solving horizons, \sys's isolated programmatic verifiers complete in a median of 56.1~s ($78\times$ faster than median agent execution, with 0 LLM calls), enabling high-throughput RLVR training loops.

\begin{insightbox}{Takeaway}
Compiled \sys environments (3,391 tasks; 229.4~GiB primary inputs, 99.5\% base-image reuse) pair hour-scale, reasoning-dense rollouts (median 61 tool calls, 152.8k clean tokens with 57.5\% explicit reasoning, and 72.6~min active solving; low-score runs $2.1\times$ longer at 108.9~min) with fast deterministic offline verification (median 56.1~s, 0 LLM calls).
\end{insightbox}

\FloatBarrier
\suppressfloats[t]

\subsection{Representative Scientific Case Studies}
\label{sec:case_studies_walkthrough}

\begin{figure}[htbp]
    \centering
    \includegraphics[width=0.99\linewidth]{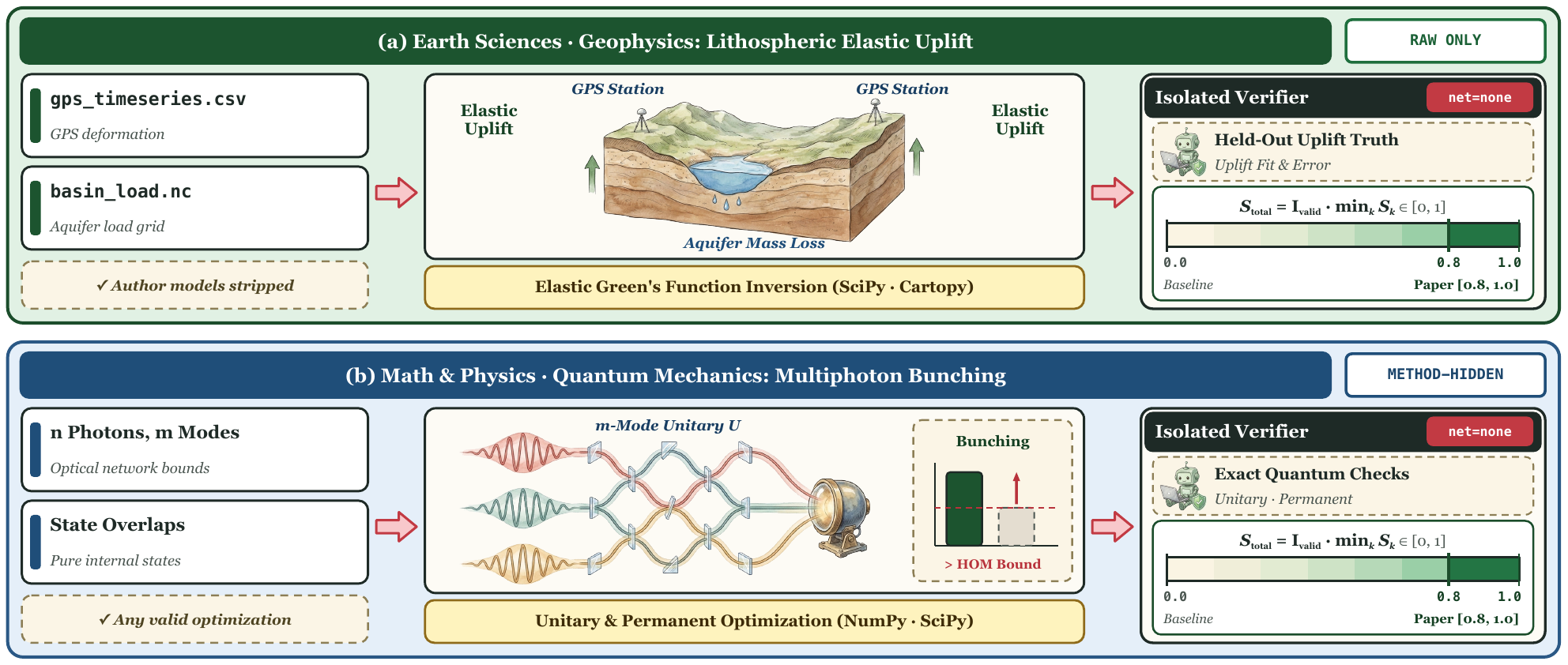}
    \caption{
    \textbf{Visual walkthrough of two contrasting scientific environments in \sys.}
    Each row reads left to right from anonymized primary inputs and isolation constraints (left), through domain modeling and offline solving (center), to the isolated offline verifier (\texttt{net=none}) scoring $S_{\text{total}} = \mathbb{I}_{\text{valid}}(\hat{s}) \cdot \min_k S_k \in [0, 1]$ against the $0.0$ baseline and $[0.8, 1.0]$ paper band (right):
    \textbf{(a)} \emph{Earth Sciences---Geophysics: Lithospheric Elastic Uplift} (\texttt{RAW ONLY}), pairing raw GPS deformation and aquifer load grids with elastic Green's function inversion (\texttt{SciPy}) and geospatial projection (\texttt{Cartopy}) against held-out uplift truth; and
    \textbf{(b)} \emph{Mathematics \& Physics---Quantum Mechanics: Multiphoton Bunching} (\texttt{METHOD-HIDDEN}), pairing primary optical network bounds and pure internal-state overlap constraints in a quantum-optics interferometer with unitary and permanent optimization (\texttt{NumPy}, \texttt{SciPy}) and exact quantum checks verifying bunching above the Hong--Ou--Mandel (HOM) bound.
    }
    \label{fig:case_studies_visual}
\end{figure}

To illustrate how \sys's modules compose end-to-end, Figure~\ref{fig:case_studies_visual} contrasts two \sys environments from opposite scientific regimes: \textbf{(a)} an observational earth-science inverse problem (\texttt{RAW ONLY}) and \textbf{(b)} a theoretical quantum-optics inverse-design task under \emph{Quantum Mechanics} (\texttt{METHOD-HIDDEN}).
Reading left to right, each row traces anonymized primary inputs and isolation rules through domain modeling atop pre-compiled stacks under blind offline solving (\S\ref{sec:base_images}--\ref{sec:isolation}) to isolated validity-gated bottleneck verification (Equation~\eqref{eq:bottleneck_min}; \S\ref{sec:scoring_math}).

\paragraph{(a) Earth Sciences---Geophysics (\texttt{RAW ONLY}).}
In this lithospheric elastic uplift task, long-term groundwater withdrawal causes aquifer mass loss and elastic crustal deformation across surrounding GPS stations (Figure~\ref{fig:case_studies_visual}a).
Under \texttt{RAW ONLY} (and method-hidden) isolation, the offline solver sees only anonymized GPS deformation records (\texttt{gps\_timeseries.csv}) and an aquifer load grid (\texttt{basin\_load.nc}), with author models stripped.
Atop the pre-compiled geophysics base stack (\texttt{SciPy}, \texttt{Cartopy}), the agent must formulate elastic Green's function inversion and geospatial projection directly from raw measurements.
An isolated verifier (\texttt{net=none}) scores predicted uplift against held-out measurements (fit and error) via the validity-gated bottleneck score $S_{\text{total}} \in [0, 1]$ (Equation~\eqref{eq:bottleneck_min}; $0.0$ baseline, $[0.8, 1.0]$ paper band), ensuring reward reflects physical inversion rather than pre-computed author fits or trivial baselines.

\paragraph{(b) Mathematics \& Physics---Quantum Mechanics (\texttt{METHOD-HIDDEN}).}
This multiphoton bunching inverse-design task challenges textbook Hong--Ou--Mandel (HOM) intuition: engineered linear optical networks can surpass the identical-photon bunching bound (Figure~\ref{fig:case_studies_visual}b).
Under \texttt{METHOD-HIDDEN} isolation, rather than observational time series, this theoretical task supplies only the primary paper's optical network bounds ($n$ photons, $m$ modes) and pure internal-state overlap constraints, permitting any valid optimization.
Atop the pre-compiled \texttt{NumPy}/\texttt{SciPy} stack, the agent must construct an $m$-mode unitary $U$ and internal states via unitary and permanent optimization to surpass the HOM bound.
Instead of matching held-out measurements, the isolated verifier (\texttt{net=none}) enforces exact quantum feasibility checks---unitarity ($U^\dagger U = I$) and unit-norm internal states via $\mathbb{I}_{\text{valid}}(\hat{s})$---alongside matrix-permanent scoring under $S_{\text{total}} \in [0, 1]$ (Equation~\eqref{eq:bottleneck_min}), extending \sys cleanly to deterministic theoretical inverse design.

Across both observational and theoretical regimes, \sys enforces a uniform contract---anonymized primary inputs, pre-compiled toolchains, blind offline solving, and isolated validity-gated bottleneck scoring---making diverse scientific tasks directly comparable under a single harness.
Appendix~\ref{app:cases} adds four walkthroughs: MATLAB-to-Octave migration, Figure~\ref{fig:framework}'s skeletal-genetics case, astronomical orbital degeneracy, and multi-condition chemical bottleneck verification.

\FloatBarrier

\subsection{Benchmarking and RLVR Evaluation Protocol}
\label{sec:eval_protocol}

To support reproducible, budget-matched benchmarking and RLVR post-training over the 3,391 synthesized \sys environments, we specify a standardized evaluation and training protocol built directly on the dual-container Harbor v1.4 contract (Appendix~\ref{app:contracts}) across four axes:
\begin{enumerate}[leftmargin=*, itemsep=1.5pt, topsep=3pt, beginpenalty=10000]
    \item \textbf{Standardized execution harness, runtime profiling, and contamination-controlled splits.}
    All evaluations execute inside the sealed Harbor v1.4 dual-container runtime (\texttt{net=none}, \texttt{[agent].\allowbreak timeout\_sec = 14400}, isolated verifier container) and report the canonical validity-gated bottleneck score $S_{\text{total}} \in [0, 1]$ (Equation~\eqref{eq:bottleneck_min}) alongside four-file \texttt{/logs/\allowbreak verifier/} diagnostics (Rule~16).
    To prevent cross-split leakage and quantify temporal memorization, train--evaluation partitions should be paper- and repository-disjoint and stratified by resolved publication dates across all 3,334 unique source articles (via full publisher metadata) relative to each evaluated model's knowledge cutoff, paired with measured \texttt{solve.sh} and \texttt{test.sh} runtime profiles.
    \item \textbf{Cross-disciplinary benchmarking metrics and failure diagnostics.}
    Frontier proprietary and open-weight agents should be compared under matched compute, wall-clock, and token budgets across all 8 macro-disciplines, contrasting Information Sciences (7.8\%, 263 tasks) against the seven non-Information Sciences macro-disciplines (92.2\%, 3,128 tasks; Table~\ref{tab:task_analysis}).
    Alongside macro- and micro-averaged $S_{\text{total}}$, reporting should include multi-run reward dispersion, paper-band ($S_{\text{total}} \in [0.8, 1.0]$) attainment rates, regime-level diagnostics parsed from \texttt{scores.json} (mean $S_k$ and per-regime attainment to expose partial progress masked by strict min-aggregation), and a standardized failure-mode breakdown distinguishing contract violations ($\mathbb{I}_{\text{valid}} = 0$), timeouts, baseline collapses, and domain-modeling errors.
    \item \textbf{RLVR post-training and reward-shaping protocol.}
    For RLVR post-training of open-weight scientific agents, training rollouts operate under latency-calibrated per-episode budgets and asynchronous container pools while reusing the same isolated verifiers as reward models.
    Because strict bottleneck minimums can create zero-variance exploration plateaus on many-regime tasks (\S\ref{sec:scoring_math}), training recipes can contrast canonical $S_{\text{total}}$ against dense shaped or curriculum rewards derived from \texttt{scores.json} (such as soft-min or annealed mean-plus-min schedules), monitor multi-turn reasoning reliability \citep{lu2026rlvrreliability}, and certify held-out cross-disciplinary generalization strictly under Equation~\eqref{eq:bottleneck_min}.
    \item \textbf{Isolation controls, scoring ablations, and quality-assurance audits.}
    Rigorous diagnostic evaluation pairs \sys's four-layer isolation against unisolated, closed-book, and cutoff-stratified controls, and compares validity-gated bottleneck scoring against binary pass/fail and arithmetic-mean aggregation.
    To validate environment calibration and verifier integrity at benchmark scale, the harness further supports automated trivial-baseline ($v_{\text{starter}}$), perturbation, and verifier privilege-hardening QA probes alongside stratified human-expert auditing of \inbuilder and \texttt{Reviewer} precision, recall, and residual workspace leakage.
\end{enumerate}

%% file: section/conclusion.tex
\section{Conclusion}
\label{sec:conclusion}

We introduced \sys, an asset-verified corpus and automated synthesis framework that converts primary \emph{Nature}-, \emph{Science}-, and \emph{Cell}-family papers with paired code and data into verifiable scientific environments at scale.
Claim-level curation (\inbuilder; \S\ref{sec:dataset}) distills 10,276 convertible papers (99.7\% backed by primary data assets; 157,680 file objects) across 8 macro-disciplines and 56 subdisciplines, which our four-module framework compiles into runnable tasks via 56 pre-compiled open-source discipline base images, a 25-rule four-agent loop (\tbuilder), four-layer \texttt{root}-aware isolation, and paper-anchored validity-gated continuous bottleneck scoring (\S\ref{sec:method}).
Across 8 macro-disciplines and 55 subdisciplines, \sys compiles 3,391 synthesized dual-container environments (92.2\% outside Information Sciences; 99.7\% \emph{Nature}/\emph{Cell}; 229.4~GiB primary inputs; 99.5\% zero-extra-package base-image reuse; 83.9\% closed-loop refinement across 3,390 traced builds) whose long-horizon research demands are corroborated across scored offline rollouts under a uniform harness (median 61 tool calls, 152.8k clean tokens with 57.5\% explicit reasoning, and 72.6~min active execution vs.\ 56.1~s offline verification; \S\ref{sec:task_analysis}--\ref{sec:case_studies_walkthrough}), establishing an isolation-hardened substrate for evaluation and reinforcement learning with verifiable rewards (RLVR).

\paragraph{Limitations.}
Four technical limitations bound the suite.
First, \sys focuses on single-node, open-asset computational studies and excludes physical wet-lab execution, restricted clinical cohorts, and multi-node HPC simulations.
Second, while four-layer isolation blocks runtime lookup and mitigates workspace leakage, it cannot eliminate pre-training memorization of published NCS articles encoded in foundation-model weights.
Third, because \inbuilder screening and \texttt{Reviewer} auditing rely on automated rules rather than human-expert spot-checking, their precision, recall, and residual leakage are not yet calibrated against human audits; likewise, the revision telemetry in \S\ref{sec:task_analysis} characterizes refinement cycles across the 3,390 traced certified builds rather than end-to-end attempted build yield, discard rates, or per-task synthesis compute cost.
Fourth, \emph{Science}-family articles are under-represented relative to \emph{Nature}- and \emph{Cell}-family journals (1.6\% of link-bearing intake and 0.3\% of the 3,391 environments), reflecting publisher-level differences in open-asset availability; moreover, this study focuses on corpus construction, automated synthesis, and environment certification, leaving systematic frontier-agent benchmarking and RLVR post-training under the \S\ref{sec:eval_protocol} protocol to future work.


\paragraph{Outlook.}
Looking ahead, the 10,276-paper convertible pool offers substantial headroom for scaling cross-disciplinary training mixtures, while approximately 1.18M additional archival NCS PDFs provide a long-term reservoir for future extraction.
Key next steps include executing large-scale frontier-agent benchmarking and RLVR post-training under the \S\ref{sec:eval_protocol} protocol, conducting human-expert audits to calibrate automated screening and leakage verification, and pairing the suite with rolling held-out refreshes from newly published articles to mitigate pre-training memorization---charting a concrete path toward empirically grounded scientific AI agents.

\ifSciEnvTechReport\else
\section*{Ethics Statement}
To support responsible and legally compliant dissemination, \sys adopts an open-recipe release architecture---distributing task specifications, pinned Dockerfiles, deterministic verifiers, and DOI/URL/hash provenance fetch manifests rather than re-hosting restricted third-party datasets or copyrighted manuscript text---paired with Datasheet/Croissant metadata and an explicit author opt-out and takedown process.
Because automated feasibility screening (\S\ref{sec:dataset_screening}) does not yet audit upstream code/data licenses (e.g., GPL, CC-BY-NC, or unlicensed repositories), verify clinical de-identification across the 549 Medicine tasks, or screen for biosecurity and offensive-cyber dual-use risks (e.g., Synthetic Biology, Microbiology, Immunology, and Cybersecurity), all three checks constitute mandatory pre-release gates prior to public artifact release.

\section*{Reproducibility Statement}
All curation rules, synthesis governance invariants, container runtime contracts, and scoring formulas needed to reproduce \sys are specified in \S\ref{sec:dataset}--\ref{sec:method} and Appendices~\ref{app:rubric}--\ref{app:contracts}, including the complete 25-rule audit rubric (Table~\ref{tab:full_25_rubric}), Harbor v1.4 dual-container layouts and mount topology, and Equations~\eqref{eq:direction_inventory}--\eqref{eq:bottleneck_min}.
The standardized harness configuration, cutoff-stratified evaluation split design, primary scoring metrics, and RLVR reward-shaping specification are documented in \S\ref{sec:eval_protocol}, while open-recipe build definitions, pinned base-image Dockerfiles, and provenance manifests support deterministic environment reconstruction subject to the pre-release compliance gates noted above.
\fi

%% file: section/appendix.tex
\input{section/appendix_related_work}

\section{Complete 25-Rule Synthesis Rubric}
\label{app:rubric}

Table~\ref{tab:full_25_rubric} lists all 25 orthogonal rules in \texttt{config/\allowbreak rubric.md} across the four domains of \S\ref{sec:synthesis} (Table~\ref{tab:rubric_summary}), enforced jointly by \texttt{Reviewer} and offline dual-container QA.

\begingroup
\footnotesize
\breakabletablett
\setlength{\tabcolsep}{3.4pt}
\renewcommand{\arraystretch}{0.99}
\begin{xltabular}{\textwidth}{@{}r >{\raggedright\arraybackslash}p{3.0cm} l >{\raggedright\arraybackslash}X@{}}
\caption{\textbf{Complete 25-rule synthesis rubric governing \tbuilder.}}
\label{tab:full_25_rubric} \\
\toprule
\textbf{\#} & \textbf{Rule Identifier} & \textbf{Domain} & \textbf{Executable Verification \& Blocking Condition} \\
\midrule
\endfirsthead
\multicolumn{4}{c}{\tablename~\thetable{} -- continued from previous page} \\
\toprule
\textbf{\#} & \textbf{Rule Identifier} & \textbf{Domain} & \textbf{Executable Verification \& Blocking Condition} \\
\midrule
\endhead
\midrule
\multicolumn{4}{r}{\textit{Continued on next page}} \\
\endfoot
\bottomrule
\endlastfoot
1 & \texttt{core\_problem\_alignment} & I. Science & Prioritize covering all core directions of the paper (covering $\ge 1$ complete core direction end-to-end with required controls and scientific metrics, permitting matched public substitute data when raw data are unavailable); reject auxiliary-plot-only tasks and allow any valid scientific method without wet-lab work. \\
2 & \texttt{experiment\_coverage} & I. Science & Inventory all paper experiments across main text, supplement, figures, and code before scoping; evaluate multi-dataset or multi-condition instances of identically named metrics separately without silent omission. \\
3 & \texttt{scientifically\_grounded} & I. Science & Ground each task in authentic research-grade computational work (data-analysis pipelines, numerical solvers, physical simulation, model fitting, or signal/image processing) over primary or scientifically matched public real-world data, rejecting textbook exercises or jargon-wrapped format conversion. \\
4 & \texttt{essential\_difficulty} & I. Science & Derive difficulty from scientific reasoning, domain modeling, or technical debugging rather than clerical formatting traps, arbitrary precision, or artificially narrowed intervals; require \texttt{Reviewer} to document the remaining independent scientific judgment and affected deliverables/metrics, rejecting formula-translation-only tasks (single-run scores or runtime alone never establish difficulty). \\
5 & \texttt{outcome\_verified} & I. Science & Grade final scientific deliverables (numerical results, fitted parameters, models, structures, or executable programs) rather than prescribing intermediate steps or specific tools. \\
6 & \texttt{source\_anonymization} & II. Privacy & Scrub paper title, authors, journal, DOI, citation metadata, upstream repository URLs, and host source paths from \texttt{instruction.md}, \texttt{task.toml}, and all solver-visible files. \\
7 & \texttt{data\_split} & II. Privacy & Partition all source data into \texttt{solver\_input} (primary inputs), \texttt{author\_result} (author-computed statistics, correlations, cluster labels, predictions, and processed matrices), and \texttt{evaluation\_reference}; strip files solvable via simple sorting/filtering and apply neutral filenames. \\
8 & \texttt{anti\_cheat\_robustness} & II. Privacy & Assess leakage assuming a \texttt{root} solver agent: reference values, hidden ground truth, and \texttt{solution/} must never enter solver image layers, Docker build context, or solver-accessible runtime paths. \\
9 & \texttt{do\_not\_modify\_enforced} & II. Privacy & Enforce read-only declarations from \texttt{instruction.md} programmatically in \texttt{tests/} with score penalties on violation, omitting unnecessary protection clauses. \\
10 & \texttt{verifiable} & III. Scoring & Ensure deterministic verification across repeated runs with explicit stochasticity handling, validating output schemas and quantitative metrics, enforcing anti-fabrication checks, and rejecting empty or constant outputs. \\
11 & \texttt{metric\_provenance} & III. Scoring & Trace every scored metric to published definitions, conditions, and condition-matched anchors $v_{\text{paper}}$ (or absolute/relative/logarithmic accuracy-error transforms with documented simple domain baselines $e_{\text{base}} > 0$), independently justifying $a \in (0.1, 0.25]$ or $b \in (0, 1]$ without back-fitting from reference scores; reject ungrounded invented metrics. \\
12 & \texttt{scoring} & III. Scoring & Map metrics onto $[0, 1]$ anchored at $0$ ($v_{\text{starter}}$) and $[0.8, 1.0]$ ($v_{\text{paper}}$) via adaptive extrapolation $a \in (0.1, 0.25]$ (default $0.2$) or power-law error shaping $b \in (0, 1]$ (independently justified, including $b=1$; Equations~\eqref{eq:score_higher}--\eqref{eq:accuracy_error}), aggregated by $S_{\text{total}} = \mathbb{I}_{\text{valid}}(\hat{s}) \cdot \min_k S_k$ with per-experiment aggregation $S_k = \mathcal{A}_k(s_{k,1},\dots,s_{k,M_k})$ defaulting to $\min_m s_{k,m}$ and adjustable by experimental structure when justified (Equation~\eqref{eq:bottleneck_min}); enforce mutually compatible full-score ceilings across metrics/experiments, anti-gaming calibration against flawed high-scoring outputs, and explicit subprocess timeouts preserving completed metrics (while distinguishing submission timeouts from platform or verifier errors). \\
13 & \texttt{test\_code\_provenance} & III. Scoring & Match metric implementations carrying \texttt{code\_ref} to the paper repository's formula, normalization, aggregation, and filtering; when \texttt{code\_ref = none}, verify absence in \texttt{code/} and exact equivalence to manuscript equations, documenting each metric's chosen $a$ or $b$ and rationale. \\
14 & \texttt{solvable} & III. Scoring & Confirm via offline Harbor validation that the reference submission \texttt{solution/\allowbreak solve.sh} executes inside the solver container and achieves total score $\in [0.8, 1.0]$ without accessing hidden answers or online resources. \\
15 & \texttt{reference\_submission} & III. Scoring & Migrate reference code/outputs cleanly from the paper repository (with documented adaptation when matched substitute data are used) into modular files under \texttt{solution/} (no $>20$-line inline heredocs in \texttt{solve.sh}), reading only \texttt{solution/} and \texttt{environment/\allowbreak data/} offline. \\
16 & \texttt{ctrf\_reporting} & III. Scoring & Write \texttt{/logs/\allowbreak verifier/\allowbreak \{ctrf.json, metrics.json, scores.json, reward.txt\}} unconditionally (with \texttt{reward.txt} a 4-decimal scalar in $[0, 1]$) even when submissions crash, time out, or are missing. \\
17 & \texttt{task\_package} & IV. Contract & Package each task in the canonical 5-item Harbor tree (\texttt{task.toml}, \texttt{instruction.md}, \texttt{environment/}, \texttt{tests/}, \texttt{solution/}), building both Dockerfiles \texttt{FROM} the domain base image and installing any extra task packages offline from \texttt{deps/}. \\
18 & \texttt{well\_specified} & IV. Contract & Provide a self-contained research challenge under the minimal-necessary-information principle specifying inputs, deliverables, and evaluation dimensions while excluding harness timeouts and boilerplate anti-cheating text; require \texttt{Reviewer} to jointly audit the prompt, evaluation specs, and visible data notes per experiment so no solving recipes leak. \\
19 & \texttt{instruction\_clarity} & IV. Contract & Keep \texttt{instruction.md} concise, outcome-focused, and flexibly structured for the task while referencing container absolute paths; strip tautologies, installed-package inventories, internal verifier anti-cheat logic, and references to \texttt{tests/} or \texttt{solution/}. \\
20 & \texttt{test\_instruction\_alignment} & IV. Contract & Enforce auditable 1-to-1 correspondence between \texttt{instruction.md} requirements and \texttt{tests/} assertions, grounding every anti-cheat check in objective contract, mathematical, or manuscript criteria rather than arbitrary empirical intervals. \\
21 & \texttt{deterministic\_reproducible} & IV. Contract & Pin all solver and verifier dependencies inside their respective images; prohibit host workspace path references or live external API/network calls so repeated offline runs yield consistent results. \\
22 & \texttt{task\_security} & IV. Contract & Prohibit credential exfiltration, unauthorized outbound traffic, untrusted downloads, host/socket escape, destructive commands, obfuscated payloads (Base64/hex \texttt{eval}), prompt injection, and background cross-task interference. \\
23 & \texttt{task\_name} & IV. Contract & Assign a descriptive, concise task slug conforming to Harbor's non-empty \texttt{org/name} format in \texttt{task.toml}. \\
24 & \texttt{resource\_configuration} & IV. Contract & Match CPU, memory, disk (\texttt{storage\_mb} $\ge 12{,}288$ in both containers), verifier timeout ($\le 3{,}600\text{~s}$ by default, enforced across internal calls), and declared runtime capabilities (e.g., multiprocessing permissions) to actual computational demands without non-standard TOML fields. \\
25 & \texttt{task\_toml\_schema} & IV. Contract & Conform strictly to Harbor \texttt{schema\_version = "1.4"} \texttt{TaskConfig} (\texttt{[verifier].environment\_mode = "separate"}, explicit top-level \texttt{artifacts}, plus a platform-registry UUID \texttt{environment\_id} metadata field, with \texttt{docker\_image} omitted in drafts/finals until container-image digest pinning). \\
\end{xltabular}
\endgroup

\clearpage
\section{Harbor v1.4 Runtime and Package Contracts}
\label{app:contracts}

\paragraph{Runtime invariants.}
Operationalizing the rubric of Appendix~\ref{app:rubric} and the task tuple of \S\ref{sec:synthesis} (Equation~\eqref{eq:harbor_tuple}), every task enforces three Harbor v1.4 runtime invariants.
First, each task pairs a 4-hour solving budget (\texttt{[agent].timeout\_sec = 14400}) with a bounded verifier timeout (\texttt{[verifier].timeout\_sec}, typically $\le 3{,}600\text{~s}$), using subprocess timeouts in \texttt{tests/\allowbreak test.sh} to halt hung submissions while preserving completed metric scores.
Second, tasks isolate execution via \texttt{[verifier].environment\_mode = "separate"} while both solver and verifier containers declare default \texttt{network\_mode = "none"} and \texttt{storage\_mb} $\ge 12{,}288$, so the two containers exchange only declared output \texttt{artifacts} copied into a fresh offline verifier.
Third, verifiers unconditionally write four diagnostics under \texttt{/logs/\allowbreak verifier/} (\texttt{ctrf.json}, \texttt{metrics.json}, \texttt{scores.json}, \texttt{reward.txt}) across normal and failure branches.

\paragraph{Mount topology, artifact trust boundary, and reference schemas.}
At runtime, solver inputs packaged under \texttt{environment/\allowbreak data/} mount at \texttt{/app/\allowbreak data/} inside the solver container, whereas \texttt{tests/} and withheld reference files mount exclusively at \texttt{/tests/} inside the separate verifier container.
Across the deliverable trust boundary, passive declarative outputs (tables, JSON, safe non-pickle arrays) are parsed directly, whereas any task invoking solver-supplied scripts or serialized objects must reject unsafe deserialization (e.g., untrusted \texttt{pickle}) and isolate execution from \texttt{/tests/} and \texttt{/logs/\allowbreak verifier/\allowbreak reward.txt}.
The listings below show the canonical Harbor layout (Rules~17, 24--25), an anonymized \texttt{instruction.md} excerpt for Appendix~\ref{app:cases} Case~2 (Rules~18--19), and the read-only \texttt{Planner} JSON schema locking \texttt{data\_split} and metric provenance (Rules~7, 11--13).

\begin{promptbox}[Canonical Five-Item Harbor Package Layout]
draft/
|-- task.toml       # Harbor v1.4 (separate, timeout_sec=14400, artifacts)
|-- instruction.md  # Blind English prompt (no hints or solution paths)
|-- environment/
|   |-- Dockerfile  # FROM <domain_base>; offline task deps
|   |-- deps/       # Optional offline wheels/tarballs
|   \-- data/       # Neutral-named solver_input raw files (-> /app/data/)
|-- tests/
|   |-- Dockerfile  # FROM <domain_base>; isolated verifier (-> /tests/)
|   |-- test.sh     # Writes 4 /logs/verifier/ diagnostics
|   \-- ...         # Withheld evaluation_reference truth
\-- solution/
    \-- solve.sh    # Offline oracle (certified [0.8, 1.0])
\end{promptbox}

\begin{promptbox}[Case 2: Anonymized Prompt Excerpt (Skeletal Genetics)]
# Objective
Determine whether developing long-bone chondrocyte elements group by shared
anatomical joint, bone identity, or fore-/hindlimb origin, and prioritize
candidate joint-associated transcription factors from the provided tables.
# Inputs (/app/data/)
- /app/data/element_motif_enrichment.tsv        (ATAC-seq accessibility)
- /app/data/element_differential_expression.tsv (differential expression)
# Deliverables & Evaluation
Emit declared cluster-assignment and regulator-ranking deliverables under
/app/results/ (scored by grouping ARI and regulator AUROC; default min-aggregated).
\end{promptbox}

\begin{promptbox}[Planner Structured Design Schema (Read-Only Over Paper Bundle)]
{
  "problem": {
    "selected_direction": "Core experimental claim & scoping",
    "research_question": "Blind scientific objective (no hints)",
    "available_inputs": "Container paths & raw field semantics"
  },
  "data_split": {
    "files": [
      {"path": "raw_obs.h5", "role": "solver_input",
       "reason": "Unprocessed measurements"},
      {"path": "fitted_couplings.csv", "role": "author_result",
       "reason": "Excluded: author-computed table"},
      {"path": "heldout_targets.tsv", "role": "evaluation_reference",
       "reason": "Withheld in tests/"}
    ]
  },
  "verifier_metrics": {
    "experiments": [
      {"name": "exp1_primary_regime", "source": "Table 1 & Methods"}
    ],
    "metrics": [{
      "name": "metric_id", "experiment": "exp1_primary_regime",
      "direction": "higher", "paper_value": 0.9136,
      "starter": 0.5000, "bound": 1.0, "a": 0.2,
      "sota": 0.99632,
      "code_ref": "code/evaluate.py::compute_metric"
    }]
  }
}
\end{promptbox}

\section{Extended Scientific Environment Case Studies}
\label{app:cases}

Extending \S\ref{sec:case_studies_walkthrough}, four environments from distinct macro-disciplines instantiate Appendices~\ref{app:rubric}--\ref{app:contracts} via open-source stacks (\S\ref{sec:base_images}), four-layer isolation (\S\ref{sec:isolation}), and validity-gated bottleneck verification (\S\ref{sec:scoring_math}).

\paragraph{Case 1: Open-source MATLAB-to-Octave substitution in blind microscopy (\emph{Information Sciences---Electronics \& Information Systems}).}
In super-resolution fluorescence microscopy, effective lateral resolution depends on the point-spread function, labeling density, illumination, and detector noise rather than nominal diffraction limits.
From uncalibrated multi-modality micrographs in \texttt{/app/data/}, solvers must recover each acquisition's spatial-frequency cut-off resolution (nm) without paired references or manual thresholds.
Whereas the upstream study implemented single-image Fourier-space phase-decorrelation analysis in proprietary \texttt{MATLAB}, the base image pre-installs headless \texttt{GNU Octave} (\texttt{octave-cli}) with Octave Forge signal/image packages alongside \texttt{scikit-image} and \texttt{SciPy}.
\tbuilder verified the migrated oracle offline via \texttt{octave-cli -{-}no-gui} while keeping the prompt language-agnostic (allowing Python, C++, or Octave without license lock-in).

\paragraph{Case 2: Semantic \texttt{data\_split} and stochasticity-tolerant dual anchors in developmental genomics (\emph{Life Sciences---Genetics}).}
Expanding Figure~\ref{fig:framework}'s skeletal-genetics case, this task tests whether developing long-bone chondrocytes group transcriptionally by anatomical joint, bone identity (opposite ends of one bone), or fore-/hindlimb origin.
Under four-layer isolation, \texttt{Planner} exposes only two anonymized read-only TSV tables---\allowbreak\texttt{element\_\allowbreak motif\_\allowbreak enrichment.tsv} (ATAC-seq) and \texttt{element\_\allowbreak differential\_\allowbreak expression.tsv} (DE)---stripping \texttt{author\_\allowbreak result} tables while withholding joint labels (\texttt{element\_\allowbreak joint\_\allowbreak labels.json}) and validated regulators (\texttt{joint\_\allowbreak reference\_\allowbreak tfs.json}) in \texttt{/tests/}.
Verification grades grouping and regulator ranking via Equation~\eqref{eq:score_higher}, contrasting bound $B$ with margin $a = 0.2$: $B = 1.0$ clamps exact recovery (\texttt{element\_\allowbreak grouping\_\allowbreak ari}, paper $\text{ARI} = 1.0$), whereas $a = 0.2$ sets a stochasticity-tolerant ceiling ($\text{sota} = 0.99632$) for \texttt{joint\_\allowbreak regulator\_\allowbreak auroc} (paper $\text{AUROC} = 0.9136 \approx 0.914$).
Valid reproduction ($\mathbb{I}_{\text{valid}}(\hat{s}) = 1$) scores $1.0$ and $0.8333 \in [0.8, 1.0]$, yielding $S_{\text{total}} = \mathbb{I}_{\text{valid}}(\hat{s}) \cdot \min(1.0, 0.8333) = 0.8333$ ($0.833$ in Figure~\ref{fig:framework}; Equation~\eqref{eq:bottleneck_min}), parameterized below.

\begin{promptbox}[Case 2: Provenance-Anchored Metric Parameterization (Skeletal Genetics)]
METRICS = {
    # Exact cluster recovery (paper_value=1.0), clamped at B=1.0:
    "element_grouping_ari": {
        "direction": "higher", "starter": 0.0, "bound": 1.0,
        "paper_value": 1.0000, "a": 0.2, "sota": 1.0000
    },
    # Regulator AUROC; a=0.2 headroom over (0.9136 - 0.5000):
    "joint_regulator_auroc": {
        "direction": "higher", "starter": 0.5, "bound": 1.0,
        "paper_value": 0.9136, "a": 0.2, "sota": 0.99632
    }
}
# At x=0.9136: (0.9136-0.5)/(0.99632-0.5) = 0.8333 in [0.8, 1.0].
\end{promptbox}

\paragraph{Case 3: Domain base toolchain grounding and physical orbital degeneracy (\emph{Mathematics \& Physics---Astronomy}).}
Recovering mutual orbital orientations of trans-Neptunian binaries from multi-epoch sky-plane astrometry tests competing planetesimal-formation theories.
Atop the \emph{Astronomy} base image (\texttt{Astropy}, \texttt{SciPy}, \texttt{emcee}, \texttt{dynesty}), the solver receives relative astrometry with $1\sigma$ uncertainties (\texttt{astrometry.csv}), geocentric ephemerides (\texttt{ephemeris.csv}), and heliocentric orbits (\texttt{heliocentric\_\allowbreak orbits.csv}), while fitted elements (\texttt{orbit\_\allowbreak reference.csv}) remain in \texttt{/tests/}.
Sky-plane projection over finite baselines induces non-convex mirror-orbit degeneracies: naive local least-squares fitting converges to spurious retrograde solutions and fails inclination-median and prograde-fraction metrics, requiring global posterior sampling with exact J2000 transforms.

\paragraph{Case 4: Multi-condition bottleneck verification in catalytic reaction networks (\emph{Chemistry---Physical \& Computational Chemistry}).}
In continuous-flow autocatalytic formose chemistry, pathways reorganize across carbon feeds, catalysts, and residence times.
Atop the \emph{Physical \& Computational Chemistry} base image (\texttt{RDKit}, \texttt{NetworkX}, ODE/optimization stacks), the task provides calibrated GC-MS and HPLC time series over 55 periodic-feed perturbation conditions organized into 14 coupled experiment groups and 50 \texttt{RDKit} reaction-SMARTS classes (\texttt{transformations.tsv}) to reconstruct condition-specific networks and catalytic activities.
Because some regimes have sparse HPLC coverage or high GC-MS noise (\texttt{*\_errors.csv}), arithmetic-mean scoring lets solvers ignore low-SNR regimes or emit constant baselines while keeping a high average.
Validity-gated bottleneck aggregation ($S_{\text{total}} = \mathbb{I}_{\text{valid}}(\hat{s}) \cdot \min_k S_k$; Equation~\eqref{eq:bottleneck_min}) blocks this shortcut by zeroing reward whenever any regime fails its baseline, enforcing validity and fidelity across all coupled conditions.

With \S\ref{sec:case_studies_walkthrough}'s two walkthroughs, these six environments span five macro-disciplines and six subdisciplines, uniting open-source toolchains, \texttt{data\_split} isolation, and validity-gated bottleneck scoring (Equation~\eqref{eq:bottleneck_min}).

%% file: section/appendix_related_work.tex
\section{Extended Related Work}
\label{app:related_work}

This appendix expands \S\ref{sec:related_work} into a paper-by-paper review along the same three axes---scientific agent benchmarks, paper-driven research worlds, and scalable agentic environment synthesis---contrasting individual systems directly against \sys (Table~\ref{tab:benchmark_comparison}).

\subsection{Scientific Agent Benchmarks}

Early scientific benchmarks either omitted interactive workspaces or achieved execution grounding only at modest scale and narrow scope. FrontierScience \citep{wang2026frontierscience} tests text-only Olympiad and rubric-graded PhD research Q\&A, while CritPt \citep{zhu2025critpt} auto-grades frontier physics challenges via sandboxed numerical, symbolic, or executable Python-function outputs (with optional coding tools); neither provides interactive containerized workspaces, primary dataset manipulation, or specialized domain toolchains. Domain-focused suites instead run specialized workflows: ScienceAgentBench~\citep{chen2025scienceagentbench} curates 102 expert-validated Python discovery tasks from 44 peer-reviewed publications across four fields (bioinformatics, computational chemistry, GIS, and psychology \& cognitive neuroscience) using Conda and post-paper Docker harnesses with programmatic and visual-rubric evaluation, while SciGym~\citep{duan2025scigym} focuses on systems-biology dry-lab experimentation and SciAgentGym~\citep{shen2026sciagentgym} evaluates multi-step tool orchestration. In ML and research engineering, ResearchEnvBench~\citep{wang2026researchenvbench} tests repository-level environment bootstrapping, PaperBench~\citep{starace2025paperbench} evaluates full ML paper replication of 20 ICML papers under hierarchical LLM-graded rubrics, and ResearchGym~\citep{garikaparthi2026researchgym} shifts to closed-loop hypothesis proposal and baseline-surpassing experimentation with proposed methods withheld.

Building on command-line execution harnesses standardized by Terminal-Bench and Harbor \citep{merrill2026terminalbench}, Terminal-Bench-Science v0.1.0 \citep{tbs2026science} distills 70 tasks across five domains (life, physical, earth, mathematical, and engineering sciences) from 920 expert proposals with binary \texttt{pytest} verifiers; its continuous repository reached 133 tasks on \texttt{main} by December 2026. Parallel curated suites likewise remain bounded at 30--200 tasks: PRBench \citep{qiu2026prbench} spans 30 physics paper-reproduction tasks, ResearchClawBench \citep{xu2026researchclawbench} covers 40 end-to-end autonomous research tasks across 10 domains with withheld reference papers and multimodal rubrics, and SciAgentArena \citep{liu2026sciagentarena} offers ${\approx}200$ stepwise-verified multi-scale biomedical and life-science tasks across five domains. These efforts establish executable environments as the right evaluation substrate, yet manual problem engineering restricts their task volume or disciplinary reach.

More recent benchmarks sharpen the trade-offs among disciplinary breadth, methodological leakage, and verification rigor. NatureBench \citep{wang2026naturebench} introduces \texttt{NatureGym}---layering per-task overlays atop a shared scientific/ML base image---to containerize 90 tasks across six domains from \emph{Nature}-family articles under a web-search-disabled, method-hidden protocol. Combining continuous SOTA-normalized gap scoring, binary leaderboard thresholds, and post-hoc LLM validity checks, it finds that frontier coding agents match published state of the art mainly when problems reduce to standard supervised-learning translation. For data-analysis reasoning, SDABench \citep{shi2026sdabench} pairs 527 real-data and 6,000 synthetic MCQ/OEQ instances across five domains (6,527 total) with zero-shot structured-JSON prompting, a single Python execution tool, and deterministic-plus-GPT-4o-fallback scoring. Inside containerized command-line harnesses (such as Claude Code and Codex), SCI-AGENT-EXAM \citep{zhong2026sciagentexam} (120 tasks across 11 fields) pairs programmatic artifact checks with a calibrated LLM report judge, whereas SciWorkBench \citep{zhang2026sciworkbench} (98 tasks across 4 experimental domains) grades offline workflows purely via an agentic LLM rubric judge. Through a multi-institutional effort, Science's Last Exam (v1)~\citep{sleteam2026sle} spans 9 domains and 113 tasks across six capability tracks and end-to-end research, pairing research databases, laboratory recordings, and domain software with programmatic Harbor verifiers, a staged end-to-end replay rubric, and post-cutoff literature audits for hypothesis discovery.

Concurrently, provenance and isolation studies expose distinct verification risks. Across 245 unique Quantum ESPRESSO tasks in isolated offline containers, DFT-Agent Bench \citep{liu2026dftagentbench} shows that execution-contract provenance gates are needed so incomplete or misdeclared runs do not earn high rubric scores---voiding 1.6\% of scored runs as an execution-contract check rather than an intentional-fraud test, while noting potential pre-training familiarity with public materials databases. On 4 CMS Open Data tasks (permitting open-web development before offline sealed-world evaluation), HEP-Ex-Bench \citep{novak2026hepexbench} motivates signal-injected sealed worlds to block literature-value recall. Meanwhile, the Agentic Science Playground \citep{ou2026playground}---an open platform hosting ${\approx}$10,000 verifiable tasks with a curated 60-task ASC-60/Science60 slice---documents an $11\times$ surge in agent-initiated shortcuts under open-wild competition (26.4\% vs.\ 2.4\% in clean-room runs). In sum, curated containerized suites (ScienceAgentBench, TB-Science v0.1.0, NatureBench, SCI-AGENT-EXAM, SciWorkBench, SLE v1, HEP-Ex-Bench, Science60) remain below 200 tasks, whereas larger suites focus on single-domain simulators or solvers (SciGym, DFT-Agent Bench), MCQ/OEQ data analysis (SDABench), or unconstrained open platforms (Playground). \sys bridges this divide via automated, isolation-hardened synthesis across 8 macro-disciplines and 55 subdisciplines (built atop 56 pre-compiled discipline base images) with sealed offline execution and separate continuous code verifiers.

\subsection{Paper-Driven Research Worlds and Training Environments}

Controlled scaffold ablations show that inference-time scientific-method loops rarely outperform base-weight sampling without parameter updates \citep{smith2026littlescientist}, motivating direct post-training on scientific manuscripts and discovery worlds under sharp scale--fidelity trade-offs. At the text-planning level, PaperGym \citep{wang2026papergym} converts arXiv manuscripts across three domains (CS, physics, and economics) into 20,000 research-plan generation instances by separating background-grounded research questions from method-derived textual rubrics, then trains planning policies via rubric-conditioned self-distillation and GRPO. Similarly, \emph{Paper-Extracted Surrogate Task Optimization} (PESTO)~\citep{qu2026pesto} addresses sparse credit assignment by decomposing 10,596 ML papers into 336,840 training question-rubric records (plus 3,964 held-out records from 221 ICLR 2026 papers) spanning gap identification, method framing, experimental design, and result interpretation. PESTO trains a 27B guidance model via SFT and RL with criterion-level LLM rubric rewards before pairing it with coding agents on executable benchmarks.

Moving to executable environments, Replica \citep{falck2026replica} constructs a 310-task figure-replication suite from 100 ML and AI-for-science papers---supplying redacted paper PDFs without author code repositories---and uses auto-generated LLM rubric judges to post-train a 27B AI Scientist orchestrator (\texttt{Faraday}) that invokes a coding agent as a tool. Scientist World \citep{lu2026scientistworld} automates paper-to-environment synthesis across 1,000 environments sourced exclusively from arXiv AI/ML preprints (\texttt{cs.CL}, \texttt{cs.CV}, \texttt{cs.AI}, \texttt{cs.LG}); it supports both an \texttt{improve} mode with reproduced author baselines in \texttt{method/} and an \texttt{innovate} mode that withholds paper prose and empties \texttt{method/}. Conversely, Openhagen Worlds \citep{lorup2026openhagen} generates procedural instances over 27 manually authored experimental-reasoning, micro-world, physics, and chemistry simulator families across 178 calibrated difficulty levels with binary $\{0, 1\}$ rewards to separate hypothesis testing from literature recall. While these worlds demonstrate the promise of literature-grounded post-training, each scales by relaxing primary-data execution, default method secrecy, or deterministic continuous verification.

\sys addresses these trade-offs along three orthogonal axes. First, for executable primary-data grounding, PaperGym and PESTO score textual plans or decision surrogates without container execution during training, Replica omits packaged datasets, Scientist World focuses on downscaled arXiv AI/ML preprints, and Openhagen Worlds uses procedural simulators. By contrast, \sys packages claim-verified primary datasets and domain toolchains across 3,391 dual-container environments spanning 55 subdisciplines (built atop 56 pre-compiled discipline base images) in all 8 macro-disciplines: Life Sciences, Medicine, Engineering, Materials Science, Chemistry, Mathematics \& Physics, Earth Sciences, and Information Sciences. Second, for default method-hidden blind solving and isolation, Replica provides redacted paper prose rather than withholding methods and Scientist World reserves method withholding for its optional \texttt{innovate} mode on arXiv AI/ML tasks. \sys instead enforces blind solving by default across all 55 populated subdisciplines, withholding methodology prose and author code while stripping pre-computed intermediate tables via \texttt{data\_split} inside sealed offline dual containers. Third, for verification integrity, PaperGym, PESTO, and Replica rely on LLM rubric judges and Openhagen Worlds uses binary $\{0, 1\}$ rewards. \sys eliminates LLM-judge variance and reward-model gaming through isolated code-based verifiers that anchor trivial or empty baselines at $0$, map published reproduction into $[0.8, 1.0]$ with a stochasticity-tolerant upper reference, and aggregate coupled experimental regimes via validity-gated weakest-experiment bottleneck scoring (Equation~\eqref{eq:bottleneck_min}). Uniting all three properties yields a certified, scalable substrate for cross-disciplinary benchmarking and RLVR post-training.

\subsection{Scalable Environment Synthesis for Agentic RL}

Extending agentic post-training and RLVR~\citep{guo2025deepseekr1} from competitive mathematics and issue-grounded software engineering \citep{jimenez2024swebench} to long-horizon agents---supported by systematic agentic data recipes \citep{raoof2026openthoughtsagent} and multi-domain knowledge-action infrastructures \citep{bai2026agentsa1}---has spurred automated environment factories. Task-synthesis pipelines construct containerized terminal tasks at scale: Endless Terminals \citep{gandhi2026endless} uses procedural generation, Nemotron-Terminal \citep{pi2026nemotronterminal} combines prompt adaptation and seed-/skill-based synthesis with pre-built domain-specific Docker images and weighted \texttt{pytest} tests for SFT, and SETA \citep{shen2026seta} pairs multi-source grounded synthesis (\texttt{SETA-Synth}) with adaptive difficulty evolution (\texttt{SETA-Evol}). Repository- and trace-based pipelines tap complementary sources: TerminalTraj \citep{wu2026terminaltraj} curates large-scale Dockerized rollouts from GitHub repositories, whereas Terminal-Universe \citep{wu2026terminaluniverse} and Trace2Env \citep{long2026trace2env} turn recorded interaction traces into reconstructed executable workspaces and agentic language world models, respectively.

Code- and skill-centered works pursue complementary routes: CodeMidas \citep{ye2026codemidas} turns open-source codebases into coding RL environments via agentic specification and test synthesis, while $\tau^\tau$-Bench \citep{shi2026hypertau} benchmarks end-to-end customer-service agent construction interactively. For skills, SkillsBench \citep{li2026skillsbench} evaluates inference-time Agent Skills on curated Docker tasks and AutoSkill \citep{yang2026autoskill} self-evolves reusable skills from user interactions without retraining. Turning skills into environments, Terminal-World \citep{cheng2026terminalworld} composes skills into shared-sandbox terminal environments with setup scripts and \texttt{pytest} verifiers, whereas SkillGym \citep{ge2026skillgym} builds Dockerized training environments from human-authored skill cards with contrastive skill-dependency checks. Yet \citet{lu2026rlvrreliability} show across both binary-success and dense-reward multi-turn RLVR that higher task win rates do not guarantee reliable visible reasoning, as within-checkpoint reliability decouples from performance and decays in later turns when agents retain stale or unsupported state beliefs. General-domain factories thus scale automated synthesis while underscoring the need for fine-grained verification and multi-turn oversight.

Primary scientific articles nonetheless pose structural obstacles absent from self-contained open-source codebases (CodeMidas), recorded interaction traces (Terminal-Universe, Trace2Env), or human-authored skill cards (SkillGym). Peer-reviewed studies scatter primary scientific data across heterogeneous external archives, depend on fragile compiled native libraries and proprietary commercial software, lack pre-existing unit-test suites, intertwine unprocessed inputs with author-derived summary tables, and evaluate coupled multi-condition problems where binary pass/fail tests erase partial scientific progress. \sys addresses these barriers in order through claim-grounded asset reconciliation (\inbuilder; \S\ref{sec:dataset}), 56 pre-compiled discipline base images (with open-source substitution where needed), a 25-rule four-agent synthesis loop (\tbuilder; Appendix~\ref{app:rubric}), four-layer \texttt{root}-aware isolation, and dual-anchored continuous bottleneck verification (\S\ref{sec:method}).